\RequirePackage{fix-cm}
\RequirePackage[T1]{fontenc}
\documentclass[journal,twoside,web]{ieeecolor}
\usepackage{generic}
\usepackage{amsmath,amssymb,amsfonts}
\usepackage{graphicx,booktabs,array,multirow}
\usepackage{textcomp}
\usepackage{cite}
\usepackage[hidelinks]{hyperref}
\usepackage{url}
\newcommand{\doi}[1]{\href{https://doi.org/#1}{\nolinkurl{#1}}}
\usepackage{microtype}
\usepackage{needspace}
\usepackage{iftex}

\ifPDFTeX\usepackage[utf8]{inputenc}\fi

\makeatletter
\def\ps@headings{\let\@oddfoot\@empty\let\@evenfoot\@empty
  \def\@oddhead{\scriptsize\sffamily\leftmark\hfil\thepage}
  \def\@evenhead{\scriptsize\sffamily\thepage\hfil\leftmark}}
\makeatother
\graphicspath{{media/}}
\allowdisplaybreaks

\newcommand{\PreservedHeading}[2]{\csname #1\endcsname*{#2}}
\begin{document}
\bstctlcite{IEEEcontrol}

\title{Wrist2HR-Twin: A Physiology-Centred Inference Pipeline from Wrist Inertial Sensing to Interpretable Personalized Heart-Rate Trajectories}

\author{Yaowen Zhang; Libera Fresiello; Ying Wang\endgraf}

\maketitle\thispagestyle{headings}

\begin{abstract}

Smartwatches measure daily heart rate (HR) but do not indicate whether it matches activity-induced metabolic demand. We present Wrist2HR-Twin, a three-stage, physiology-centered pipeline that estimates personalized HR trajectories from wrist motion data through metabolic-proxy estimation (Module 1), oxygen-uptake estimation (Module 2), to HR estimation with interpretable physiological outputs (Module 3). The pipeline was internally validated on an 8-participant daily-life simulation dataset and externally validated on 33 healthy adults. We assessed accuracy, physiological interpretability and plausibility, and error localization for Wrist2HR-Twin, meanwhile benchmarked against eight sole data-driven models. Compared to the pipeline's core deep learning component (multilayer perceptron; MLP), ours achieves identical median HR estimation error internally (mean absolute error [MAE]: 7.0 vs. 7.0 bpm) but significantly higher error externally (13.8 vs. 8.4 bpm). For plausibility, all HR estimates of the Wrist2HR-Twin and benchmark models were physiologically plausible within the range of 40--220 bpm and hold strong positive median Spearman correlation between estimated HR and measured VO\textsubscript{2} (\(\rho_{\mathrm{s}} > 0.705\)). For interpretability, our pipeline additionally outputs VO\textsubscript{2}, intermediate gas-exchange states and metabolic-hemodynamic parameters, mostly physiologically consistent with prior studies. For error localization, replacing Module 1 outputs with metabolic equivalent of task references reduced externally-validated HR MAE from 13.8 to 5.1 bpm. Its MAE was significantly lower than or competitive with the MET-driven benchmark models except the CNN-LSTM. The current bottleneck highlights the limitations of translating wrist motion-derived mechanical energy into a physiologically meaningful metabolic demand proxy, motivating future development of a dedicated biomechanical-to-metabolic coupling module to bridge these two behavioral and physiological layers.

\end{abstract}

\par

\section*{1 Introduction}

Wrist-worn smartwatches make continuous heart rate (HR) monitoring accessible in daily life, yet raw HR readings alone cannot distinguish whether cardiovascular fluctuations are driven by routine physical activities or by intrinsic factors such as emotion, stress and underlying pathology. Addressing this challenge requires a personalized physiological digital twin capable of contextualizing wearable data against an individual's expected physiological baseline, thereby disentangling intrinsic health changes from daily-life confounders \cite{tanade2024digital,nazaret2023personalized}. Crucially, modern wrist-worn devices already integrate inertial measurement units (IMUs) alongside photoplethysmography (PPG) sensors, providing continuous, unobtrusive measurements of real-world physical behavior (e.g., movement intensity, posture, and daily activity patterns) to inform such a twin in free-living settings \cite{kaetheeswaran2026heartwatch,ahmadi2026propass}. Leveraging the strong, individual-specific coupling between physical activity demands and cardiovascular dynamics \cite{bowman2021physiology,vandeven2025adjustment}, these IMU signals can infer an individual's expected activity-induced HR baseline, allowing unexplained discrepancies against simultaneously recorded PPG HR to flag autonomic dysregulation or early cardiovascular pathology \cite{chen2025hrperstep}.

Wrist motion offers a practical kinematic input because it is routinely recorded by wrist-worn wearables, such as smartwatches and fitness bands, and has been widely leveraged to reduce reliance on continuous optical sensing, mitigate motion-related photoplethysmographic interference, and enable multimodal wearable fusion \cite{celik2023fusion,quer2020variability,temko2017accurate,reiss2019deepppg}. To translate physical activity and wearable signals into HR trajectories, existing methods broadly fall into two paradigms: purely data-driven models and mechanistic physiological models. Data-driven models can flexibly learn complex, nonlinear mappings directly from wrist motion without requiring explicit domain equations \cite{mcconville2018online,pacheco2024learning}, yet they lack physiological interpretability because their predictions leave underlying metabolic demand and cardiovascular responses implicit. An interpretable framework should instead expose these intermediate quantities for hidden physiological variable investigation, error examination along the movement-to-demand-to-HR pathway, and determining whether longitudinal HR changes align with altered metabolic demand or distinct cardiovascular adaptations at comparable workload. Conversely, mechanistic physiological models provide transparent insight by explicitly formulating cardiorespiratory and HR dynamics in response to exercise intensity \cite{magosso2002cardiovascular,fresiello2016model,zakynthinaki2015kinetics}, but their fixed parameterizations and well-controlled input requirements make them difficult to apply directly to heterogeneous wrist movements in daily-life monitoring. Hybrid AI combines the flexibility of data-driven models with the interpretability of physiological models, but existing studies leave open how to infer metabolic-induced HR from wrist motion across various daily activities. Apple researchers used workout and HR history to learn an oxygen-demand function that drives a physiological HR model only during running activities \cite{nazaret2023personalized}. Another study validated their VO\textsubscript{2} estimates against calorimetry during running, but their model used HR to estimate VO\textsubscript{2}, leaving the pathway from motion-derived VO\textsubscript{2} to expected HR untested \cite{gahtan2025labtowrist}. Extending these existing approaches to everyday activities presents coupled challenges across the entire movement-to-HR physiological system. Specifically, free-living monitoring involves highly task-dependent mappings between localized wrist motion and whole-body metabolic demand, non-steady-state oxygen uptake (VO\textsubscript{2}) kinetics driven by frequent, intermittent activity transitions, and complex autonomic HR dynamics across low-intensity behaviors, recovery phases, and postural shifts. Accordingly, despite the explicit physiological chain linking wrist motion, metabolic demand, oxygen uptake and HR, a framework for personalized HR references across daily activities is still missing.

We hypothesized that a physiology-centered interpretable inference pipeline can estimate individual's personalized HR trajectory based on their wrist movement during daily life physical activities. Specifically considering the explicit physiological chain, we introduced a wrist IMU-based metabolic proxy estimator (Module 1) and chained it sequentially with our preceding studies: the physiological model-based extended Kalman filter (PM-EKF; Module 2) that estimates physical activity energy expenditure represented by oxygen uptake (VO\textsubscript{2}) from the metabolic proxy \cite{que2026pmekf}, and the physiological model-based neural network (PMB-NN; Module 3) that infers HR from the VO\textsubscript{2} via a neural network model with explicit physiological constraints \cite{zhang2026pmbnn}, to map wrist inertial sensing to personalized HR trajectories. Within this hybrid architecture, the pipeline is capable of estimating the hidden variables of metabolic, respiratory and cardiovascular systems that wrist wearables do not directly measure.

In addition, we assess the whole pipeline's HR accuracy, physiological interpretability and plausibility using a three-tier hierarchical assessment: (1) end-to-end expected-HR estimation performance; (2) principal intermediate module outputs, namely the metabolic proxy (Module 1) and estimated VO\textsubscript{2} (Module 2); and (3) parameters and variables of mechanistic models embedded in each, comprising activity intensity (Module 1), five gas-exchange states including alveolar partial pressures, mixed-venous concentrations and ventilation (Module 2), and six personalized metabolic--hemodynamic parameters (Module 3). Because each intermediate quantity serves a defined mechanistic role and can be compared against physiological or activity references, this modular design enables isolated error characterization across the wrist-to-metabolic mapping, oxygen-uptake dynamics, and personalized HR inference.

\section*{2 Method}

\subsection*{2.1 Wrist2HR-Twin pipeline}

Wrist2HR-Twin comprises three connected modules (Fig. 1a). Wrist acceleration and angular velocity are the motion inputs at deployment. First-tier output is the personalized PMB-NN estimated HR trajectory. Second-tier outputs are metabolic proxy and oxygen uptake (VO\textsubscript{2}). Third-tier outputs are the mechanistic readouts including activity intensity, gas-exchange variables and physiologically relevant metabolic-hemodynamic parameters.

\textbf{Module 1} estimates the metabolic proxy supplied to the PM-EKF using wrist IMU data. Initially, wrist IMU features are utilized to classify activity intensity into low, moderate, or moderate-high categories, and to estimate the probability of each intensity. Subsequently, both the estimated intensities and the wrist IMU features serve as inputs to derive the metabolic proxy. The reference metabolic proxy is constructed from synchronized pelvis and bilateral-thigh IMUs for training supervision \cite{que2026pmekf}. Further implementation details are provided in Supplementary Method S1.

\textbf{Module 2} applies the previously reported PM-EKF gas-exchange mathematical model \cite{que2026pmekf} to infer oxygen uptake from the metabolic proxy. In this study, measured HR is replaced by a fixed 70-bpm input to avoid relying on ground-truth HR during inference, and the intensity-dependent efficiency factor used in kinetic-to-metabolic proxy conversion is set to 0.012 for moderate-high intensity and 0.060 otherwise \cite{que2026pmekf}. Respiratory quotient is fixed at 0.8, and the initial physiological state depends on the inferred intensity. Time-varying measured VO2 in the internal dataset provides the evaluation reference. Detailed settings that differ from \cite{que2026pmekf} are specified in Supplementary Method S2.

\textbf{Module 3} applies the previously developed personalized PMB-NN that combines neural network (multilayer perceptron (MLP) used in \cite{zhang2026pmbnn}) with a simplified metabolic-hemodynamic mathematical model, linking VO\textsubscript{2} with stroke volume, peripheral resistance, and mean arterial pressure \cite{zhang2026pmbnn}, to estimate HR from VO\textsubscript{2}. In this study, we input the estimated VO\textsubscript{2} time series together with its first difference and exponentially weighted moving average to represent current metabolic demand, short-term changes, and recent metabolic history, providing temporal context for cardiovascular adjustment during activity transitions and recovery. Each participant's personalized training-set PM-EKF estimated VO\textsubscript{2} and measured HR are applied to personalized calibrate the PMB-NN model. The neural network output is the primary predicted-HR trajectory while the parameters are mechanistic readouts. (Supplementary Method S3).

\begin{figure*}[!tp]\centering

\includegraphics[width=.92\textwidth]{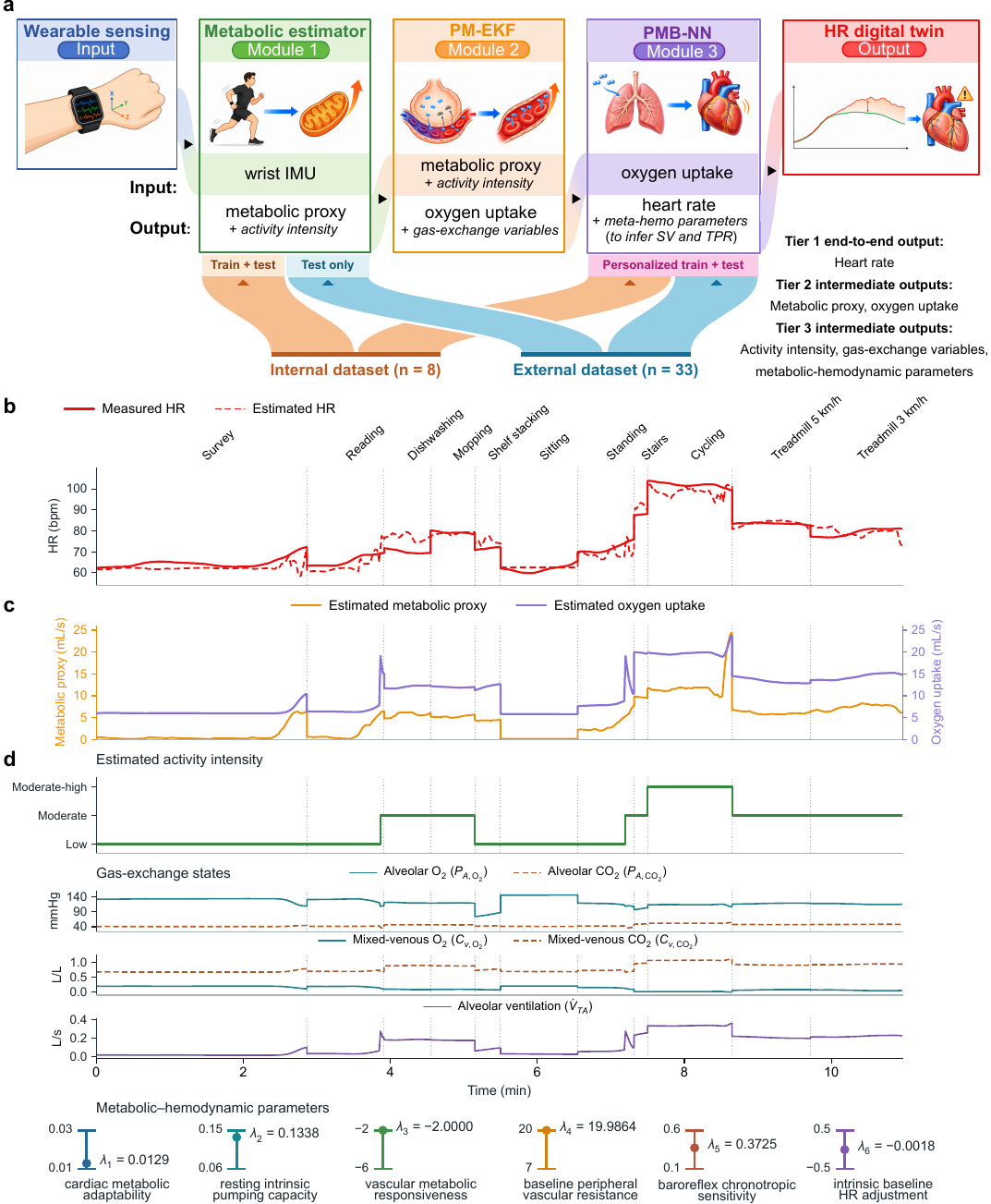}

\vspace{3pt}

{\footnotesize\noindent
\textbf{Figure 1. Overview of Wrist2HR-Twin, validation design, and three tiers of physiological outputs.}
\textbf{(a)} The wrist-driven inference pipeline. Module 1 estimates activity intensity and an oxygen-equivalent metabolic proxy from wrist inertial measurement unit (IMU) signals. Module 2, a physiological-model-based extended Kalman filter (PM-EKF), integrates these inputs with a physiological gas-exchange model to estimate oxygen uptake and associated gas-exchange states. Module 3, a physiological-model-based neural network (PMB-NN), estimates personalized heart rate (HR) from oxygen uptake under physiological constraints involving six metabolic--hemodynamic parameters. Orange and blue bands indicate the use of internal ($n=8$) and external ($n=33$) datasets, respectively. Module 1 undergoes internal leave-one-subject-out validation and external testing after training on all eight internal participants. Module 3 undergoes participant-specific personalized training and testing in both datasets.
\textbf{(b) Tier 1 output.} Measured (solid red) and estimated (dashed red) HR.
\textbf{(c) Tier 2 outputs.} Estimated metabolic proxy (orange, left axis) and oxygen uptake (purple, right axis).
\textbf{(d) Tier 3 outputs.} Estimated activity intensity, five gas-exchange states, and six participant-specific metabolic--hemodynamic parameters. The gas-exchange states comprise alveolar oxygen and carbon dioxide partial pressures ($P_{A,\mathrm{O}_2}$, $P_{A,\mathrm{CO}_2}$), mixed-venous oxygen and carbon dioxide contents ($C_{v,\mathrm{O}_2}$, $C_{v,\mathrm{CO}_2}$), and total alveolar ventilation ($\dot{V}_{TA}$). The six parameters characterize the relationships between oxygen uptake and stroke volume (SV; $\lambda_1,\lambda_2$), oxygen uptake and total peripheral resistance (TPR; $\lambda_3,\lambda_4$), and changes in mean arterial pressure and HR ($\lambda_5,\lambda_6$). Capped vertical lines indicate the predefined physiological bounds~\cite{zhang2026pmbnn}, and solid circles indicate the fitted values. Panels~(b)--(d) depict internal participant~6. All time series share the same held-out Module~3 test samples, with personalized training intervals omitted and dotted vertical lines separating concatenated activity segments.
\par}

\end{figure*}

\subsection*{2.2 Datasets}

The datasets support different steps of pipeline development and assessment (Table I). Here, internal validation evaluates within-cohort performance via leave-one-subject-out (LOSO) cross-validation for Module 1 alongside participant-specific personalized training for Module 3, whereas external validation assesses cross-dataset generalization on independent public cohorts by transferring Module 1 pretrained on the full internal dataset prior to Module 3 personalized training. The internal dataset contains eight-person multimodal data collected in our previous study \cite{que2026pmekf}. Wrist and multi-segment IMUs support training of Module 1, measured VO\textsubscript{2} assesses Module 2, and measured HR supports personalized training and testing of Module 3. The external datasets, BITS-2 ADL and PAMAP2, are publicly available \cite{nandi2024inertial,reiss2012introducing} and applied for additionally testing the pipeline's performance with Module 1 pretrained on the internal dataset. They contain wrist IMU, HR, and activity labels. All wrist IMU recordings contain both acceleration (ACC) and angular velocity (GYRO).

\begin{table}[!t]

{\footnotesize\noindent \emph{Table I. Datasets for internal and external validation. Age and duration are medians (minimum, maximum). Duration is the number of analysed 1-Hz samples per selected recording, converted to minutes. ACC: acceleration; GYRO: angular velocity; HR: heart rate;} \(\dot{V}O_{2}\)\emph{: oxygen uptake.}\par}\vspace{3pt}

{\fontsize{7.1}{8.0}\selectfont
\setlength{\tabcolsep}{2pt}\renewcommand{\arraystretch}{1.0}
\begin{tabular}{>{\raggedright\arraybackslash}p{\dimexpr 0.310000\linewidth-4pt\relax}>{\centering\arraybackslash}p{\dimexpr 0.230000\linewidth-4pt\relax}>{\centering\arraybackslash}p{\dimexpr 0.230000\linewidth-4pt\relax}>{\centering\arraybackslash}p{\dimexpr 0.230000\linewidth-4pt\relax}}
\toprule
 & \textbf{Internal} & \textbf{BITS-2 ADL} & \textbf{PAMAP2} \\
\midrule
People / recordings & 8 / 8 & 24 / 24 & 9 / 9 \\
Age (years) & 23 (23,49) & 24 (20,46) & 26 (23,32) \\
Male / female & 5 / 3 & 16 / 8 & 8 / 1 \\
Duration (min) & 46.3 (32.3,55.0) & 13.7 (11.8,17.0) & 41.6 (26.5,45.4) \\
Total duration (h) & 6.1 & 5.6 & 5.8 \\
Wrist ACC+GYRO, HR & Yes & Yes & Yes \\
Measured \(\dot{V}O_{2}\), multisegment IMUs & Yes & No & No \\
\bottomrule
\end{tabular}
}

\end{table}

\subsubsection*{2.2.1 Internal dataset}

The internal dataset from \cite{que2026pmekf} includes ten healthy participants aged 23--49 years and is used for the Wrist2HR-Twin internal validation described in the section 2.4. Data from eight participants were included in this study while the remaining two participants were excluded because their recordings contained gaps. The participants completed sedentary tasks, household activities, stair climbing, cycling, and treadmill walking. The analysis used 30-Hz Movella Xsens DOT IMUs at the wrist, pelvis, and both thighs \cite{cudejko2022validity}, 80-Hz ECG from the CardioBan Kit \cite{escrivaes2025ecg}, and breath-by-breath VO\textsubscript{2} and VCO\textsubscript{2} from the COSMED K5 \cite{deblois2021cosmed}.

\subsubsection*{2.2.2 External datasets }

Two external datasets are used for the Wrist2HR-Twin external validation described in the section 2.4. 1) The selected BITS-2 ADL cohort comprised 24 participants aged 20--46 years who were labelled as having no existing health issues \cite{nandi2024inertial}. Its 16 daily-life and exercise activities included walking, jogging, jumping, stair ascent/descent, sitting transitions, arm swinging, and lying transitions. We use 20-Hz triaxial acceleration and gyroscope data and 1-Hz HR from a custom left-wrist wearable. 2) PAMAP2 included nine healthy participants aged 23--32 years performing household, locomotor, and exercise activities \cite{reiss2012introducing}. We use the dominant-wrist Colibri IMU's 100-Hz triaxial acceleration and gyroscope signals and 9-Hz HR.

\subsection*{2.3 Pre-processing}

All datasets are converted to a common 1-Hz tabular representation before modelling. For the internal dataset \cite{que2026pmekf}, orientation information was used to remove gravity, followed by band-limited filtering and cumulative trapezoidal integration to estimate velocity. ECG-derived HR, multi-location acceleration and angular velocity, and breath-by-breath VO\textsubscript{2} are synchronized and resampled to 1 Hz. Dataset-specific processing was completed before this harmonization step.

For BITS-2 ADL, acceleration, angular velocity, and HR are ordered using the released timestamps and resampled to 1 Hz. For PAMAP2, dominant-wrist accelerometer and gyroscope channels were extracted, activity identifiers are mapped to names, and wrist IMU and HR were resampled to the shared 1-Hz representation.

Across all datasets, triaxial velocity is estimated from triaxial acceleration using cumulative trapezoidal integration after dataset-appropriate gravity removal and high-pass filtering/detrending for drift control (see Supplementary Method S1). The total velocity is then calculated as the Euclidean norm of the three velocity components. To match the offline evaluation setup, signal percentile scaling and postprocessing smoothing used the complete unlabeled recordings. This harmonized representation allows models trained on the internal dataset to be evaluated consistently across external datasets with different devices, sampling rates, and activity protocols.

\subsection*{2.4 Training and participant-specific personalized training}

For the internal validation, Module 1 is trained on seven participants and tested on the held-out participant using leave-one-subject-out (LOSO) cross-validation. Module 2 inputs the testing results of activity intensity and metabolic proxy from Module 1 and outputs estimated VO\textsubscript{2}. Module 3 is personalized calibrated using 80\% the estimated VO\textsubscript{2} and measured HR, then tested on the held-out 20\% test set. Specifically, each subject recording was segmented according to the available activity marker. Within each activity segment, samples were kept in their original temporal order and split into a front personalized training portion and a back test portion \cite{zhang2026pmbnn}. The personalized training portions from all activities were then concatenated to form the subject-specific training set, and the corresponding held-out portions were concatenated to form the subject-specific test set. This design ensures that the training and testing sets both contain all available activity types while preserving the forward temporal order within each activity.

For the external validation, pretrained Module 1 from all eight subjects' data of internal dataset is direct tested on the external dataset. Module 2 receives the Module 1's outputs and then Module 3 is personalized calibrated as internal validation.

\subsection*{2.5 Model evaluation}

The evaluation follows the three-tier hierarchical assessment framework. We first quantify first-tier end-to-end HR performance in aspect of accuracy and plausibility from the complete pipeline and compare with direct wrist-IMU-to-HR data-driven models. We then assess the validity of the intermediate second, third-tier outputs including activity intensity, VO\textsubscript{2}, gas-exchange variables and metabolic-hemodynamic parameters. Finally, post hoc controlled substitutions and paired error analyses localize propagation across the serial modules. Metrics are calculated within each subject before group aggregation.

\subsubsection*{2.5.1 Accuracy and physiological plausibility evaluation }

For accuracy, VO\textsubscript{2} and HR estimation are evaluated using four regression metrics: root mean squared error (RMSE), mean absolute error (MAE), coefficient of determination (R\textsuperscript{2}), and Pearson correlation coefficient (r). Supplementary Method S4 provides their mathematical definitions.

For plausibility, the distribution of HR estimation within 40--220 bpm provides a broad numerical plausibility screen \cite{vanesch2025camera}. For each participant in the internal dataset, we assess the expected positive association \cite{zhang2026pmbnn} between estimated HR and measured VO\textsubscript{2} using Spearman's correlation (\(\rho_{\mathrm{s}}\)) on each participant's test set. Participant coefficients are summarized as median (minimum, maximum). External dataset's \(\rho_{\mathrm{s}}\) is not applicable because VO\textsubscript{2} is unmeasured.

Eight direct wrist-IMU-to-HR benchmarks use exactly the same personalized training and test settings after activity-type-partitioned 8:2 temporal splitting and concatenating: ridge regression \cite{hoerl1970ridge}, Extra Trees \cite{geurts2006extremely}, histogram gradient boosting (HGB) \cite{friedman2001greedy}, a multilayer perceptron (MLP), one-dimensional ResNet-34/50/101 \cite{he2016deep,fawaz2019deep}, and CNN-LSTM \cite{wilkosz2021multiheaded}. Supplementary Method S4 lists detailed benchmark architectures.

Throughout, we compare participant-level MAE, distribution within 40--220 bpm and \(\rho_{\mathrm{s}}\) using paired, two-sided Wilcoxon signed-rank tests between our pipeline and each benchmark, and define significance as Holm-adjusted \(p_{\mathrm{H}} < 0.05\). For each metric, we apply Holm correction across the eight pipeline-to-benchmark comparisons within each validation setting. We also estimate unadjusted 95\% confidence intervals for median within-participant MAE differences using 10,000 paired bootstrap resamples.

\subsubsection*{2.5.2 Physiological interpretability from intermediate-state validity}

We assess physiological interpretability by evaluating the second- and third-tier outputs. For second-tier oxygen uptake (VO\textsubscript{2}), we compare Module 2 estimates with measured VO\textsubscript{2} across all internal recordings using the four regression metrics defined in Section 2.5.1. In both validation settings, we calculate the percentage of VO\textsubscript{2} estimates within the pooled internal measurement range (4.1--42.5 mL/s). For third-tier activity intensity, we compare Module 1 predictions with the three internal protocol categories using accuracy before and after smoothing, balanced accuracy, and class-specific recall. For each of the five Module 2 gas-exchange states, we calculate the percentage of estimates within the intensity-specific reference range reported in PM-EKF \cite{que2026pmekf}. We select the applicable range at each time point using protocol intensity internally and activity-label-derived MET intensity externally. We report the six metabolic--hemodynamic parameters fitted by Module 3 for each internal participant. For each parameter and validation setting, we calculate the percentage of participants whose fitted value falls within the empirical min--max range reported in PMB-NN \cite{zhang2026pmbnn} and, separately, the percentage within the bounds imposed during fitting.

\subsubsection*{2.5.3 Cross-module error localization}

To examine how errors propagate through the pipeline, we introduce reference inputs at the entry to Module 2 or Module 3 and compare the resulting HR errors with those of the original pipeline (Supplementary Table S4). Internally, the current pipeline is denoted by I0. Variant I (I1) replaces only the intensity supplied to Module 2 with protocol intensity, while retaining the same wrist-estimated metabolic proxy as I0. Variant II (I2) supplies protocol intensity and a metabolic proxy calculated directly from measured pelvis and bilateral-thigh IMUs to Module 2, whose oxygen-uptake estimate is passed to Module 3. Variant III (I3) retains the same protocol intensity as I2 but replaces its multisegment proxy with an activity-label-derived MET observation before Module 2. Variant IV (I4) supplies measured VO\textsubscript{2} directly to Module 3, bypassing Modules 1 and 2. We compare each internal variant with I0 using paired, two-sided Wilcoxon signed-rank tests, apply Holm correction across these four comparisons and define significance as Holm-adjusted \(p_{\mathrm{H}} < 0.05\).

Externally, activity labels supply an approximate metabolic equivalent of task (MET) reference because \(\dot{V}O_{2}\) is unmeasured. Central activity values are selected using the activity descriptions and published MET conventions \cite{jette1990metabolic}; the complete operational mapping is in Supplementary Table~S6. The diagnostic signal is

\[{\dot{V}O_{2}}_{\mathrm{MET}} = \frac{\mathrm{MET} \times 3.5 \times m}{60}\quad(\mathrm{mL/s}),\tag{1}\label{eq:met-vo2}\]

where \(m\) is body mass in kg. MET values below 3, from 3 to below 6, and at least 6 define diagnostic intensity classes. Externally, the current baseline is denoted by E0. Variant I (E1): activity-label-derived intensity and MET-derived metabolic proxy replace both Module 1 outputs, and the resulting Module 2 VO\textsubscript{2} estimate is supplied to Module 3. Variant II (E2): MET-derived VO\textsubscript{2} is supplied directly to Module 3, bypassing Module 2. We compare E1 and E2 separately with E0 using paired, two-sided Wilcoxon signed-rank tests and apply Holm correction across these two comparisons.

Finally, we train the eight benchmarks listed in Section 2.5.1 to estimate HR directly from MET-derived VO\textsubscript{2} using the same external personalized training and test samples. For each HR accuracy metric, we compare E1 with each MET-to-HR benchmark using paired, two-sided Wilcoxon signed-rank tests and apply Holm correction across the eight comparisons.

\section*{3 Results}

Table II summarizes the key results of Wrist2HR-Twin in terms of the subsections below.

\begin{table*}[!t]

{\footnotesize\noindent \textbf{Table II. Three tier outputs performance in the internal and external cohorts.}\par}\vspace{3pt}

{\fontsize{8}{9}\selectfont
\setlength{\tabcolsep}{3pt}\renewcommand{\arraystretch}{1.0}
\begin{tabular}{>{\raggedright\arraybackslash}p{\dimexpr 0.70000\linewidth-6pt\relax}>{\raggedright\arraybackslash}p{\dimexpr 0.100000\linewidth-6pt\relax}>{\raggedright\arraybackslash}p{\dimexpr 0.100000\linewidth-6pt\relax}>{\centering\arraybackslash}p{\dimexpr 0.100000\linewidth-6pt\relax}}
\toprule
\textbf{\textbf{Readout or comparison}} & \textbf{\textbf{Source}} & \textbf{\textbf{Internal}} & \textbf{\textbf{External}} \\
\midrule
\multicolumn{4}{>{\raggedright\arraybackslash}p{\dimexpr 1.000000\linewidth-6pt\relax}}{\textbf{\textbf{Tier 1 end-to-end output}}} \\
\midrule
Estimated HR accuracy, MAE (bpm) & Module 3 & 7.0 & 13.8 \\
Estimated HR within 40--220 bpm & Module 3 & 100\% & 100\% \\
Estimated HR versus measured VO\textsubscript{2}, Spearman \(\rho_{\mathrm{s}}\) & Module 3 & 0.806 & -\/- \\

\midrule
\multicolumn{4}{>{\raggedright\arraybackslash}p{\dimexpr 1.000000\linewidth-6pt\relax}}{\textbf{\textbf{Tier 2 intermediate outputs}}} \\
\midrule

Estimated VO\textsubscript{2} accuracy, MAE (mL/s) & Module 2 & 3.41 & -\/- \\
Estimated VO\textsubscript{2} within the internal measured range (4.1--42.5 mL/s) & Module 2 & 95.19\% & 100\% \\

\midrule
\multicolumn{4}{>{\raggedright\arraybackslash}p{\dimexpr 1.000000\linewidth-6pt\relax}}{\textbf{\textbf{Tier 3 intermediate outputs}}} \\
\midrule
Activity intensity classification accuracy & Module 1 & 68--89\% & -\/- \\
Five gas-exchange states within intensity-specific ranges \cite{que2026pmekf} & Module 2 & 4.45--49.22\% & 3.75--56.54\% \\
Parameters connecting VO\textsubscript{2} and stroke volume (\(\lambda_{1}\), \(\lambda_{2}\)) within the empirical ranges \cite{zhang2026pmbnn} & Module 3 & 7/8, 8/8 & 7/33, 33/33 \\
Parameters connecting VO\textsubscript{2} and peripheral resistance (\(\lambda_{3}\), \(\lambda_{4}\)) within the empirical ranges \cite{zhang2026pmbnn} & Module 3 & 8/8, 5/8 & 32/33, 24/33 \\
Parameters connecting changes in mean arterial pressure and HR (\(\lambda_{5}\), \(\lambda_{6}\)) within the empirical ranges \cite{zhang2026pmbnn} & Module 3 & 6/8, 3/8 & 15/33, 8/33 \\
\bottomrule
\end{tabular}
}

\end{table*}

\subsection*{3.1 HR accuracy and physiological plausibility relative to benchmarks }

In internal validation, our pipeline yields higher median HR error than the top-performing data-driven benchmarks (e.g., ResNet-50), although none of the pairwise MAE differences reach statistical significance after Holm correction due to the small sample size (n = 8, where the minimum attainable Holm-adjusted p-value is 0.0625). For our pipeline, the median HR MAE is 7.0 bpm, RMSE is 10.3 bpm, R\textsuperscript{2}=0.71, and \(r = 0.86\) (Supplementary Table S2). All pipeline test estimates are within 40--220 bpm, and the median Spearman correlation between estimated HR and measured oxygen uptake is 0.806 (range 0.629--0.923; Supplementary Table S3). Among the eight benchmarks, our pipeline's core deep learning component MLP achieves median MAE of 7.0 bpm (\(p_{\mathrm{H}} = 0.7422\)). ResNet-50 as the most accurate one achieves the lowest median MAE of 2.2 bpm (\(p_{\mathrm{H}} = 0.0625\)). The difference between our pipeline and ResNet-50 on MAE medians is 4.8 bpm, while the median paired difference is 3.8 bpm (95\% bootstrap interval 1.9--7.1). All benchmarks have median HR-range compliance of 100\%. Benchmark median HR--VO\textsubscript{2} Spearman correlations range from 0.705 to 0.857, with no significant differences from the pipeline (\(p_{\mathrm{H}} = 1.000\)). Figure 1c shows one representative illustration of measured and estimated HR and VO\textsubscript{2} for participant 6. The participant-level complete HR accuracy metrics are provided in Supplementary Table S1, Panel B.

External validation yields plausibility competitive with the best benchmark model, while our pipeline's accuracy is worse. For our pipeline, the median HR MAE of 13.8 bpm, RMSE of 18.3 bpm, R\textsuperscript{2}=0.10, and \(r = 0.52\) (Supplementary Table S2). All pipeline test estimates are within 40--220 bpm. Among the eight benchmarks, MLP achieves median MAE of 8.4 bpm (\(p_{\mathrm{H}} < 0.001\)). CNN--LSTM achieves the lowest median MAE of 6.0 bpm. The difference between group medians is 7.8 bpm, and the median paired difference is 6.0 bpm (95\% bootstrap interval 4.1--8.8; \(p_{\mathrm{H}} < 0.001\)). All eight benchmarks have significantly lower MAE than the pipeline. All benchmarks have median HR-range compliance of 100\%, showing that this broad range screen does not distinguish the pipeline from benchmark models (Supplementary Table S3).

\subsection*{3.2 Physiological validity of intermediate states}

Module 1 generally classifies low- and moderate-intensity activities more accurately than moderate-high-intensity activities. Smoothed internal LOSO accuracy ranges from 0.68 to 0.89, with balanced accuracy ranging from 0.62 to 0.85 (Supplementary Table S1, Panel A). Low- and moderate-intensity recall are generally higher, whereas moderate-high-intensity recall ranges from 0.00 to 0.74, indicating inconsistent recognition of this class across participants.

Module 2 achieves the best participant-level R\textsuperscript{2} close to that reported in our previous work \cite{que2026pmekf}, but its worst-case performance is substantially poorer. Participant-specific R\textsuperscript{2} ranges from \(-0.18\) to 0.90, with median MAE of 3.41 mL/s, RMSE of 5.10 mL/s, R\textsuperscript{2}=0.58, and \(r = 0.87\). Figure 1c illustrates the activity-related changes in measured and estimated oxygen uptake alongside local discrepancies, and Supplementary Table S1, Panel B provides participant-level results. 95.19\% of internal and 100\% of external VO\textsubscript{2} estimates lie within the internal measured range.

Agreement with the intensity-specific reference ranges is limited for the five gas-exchange states: within-range percentages range from 4.45\% to 49.22\% internally and from 3.75\% to 56.54\% externally. Mixed-venous O\textsubscript{2} and CO\textsubscript{2} contents show particularly low agreement (7.84\% and 4.45\% internally; 16.70\% and 3.75\% externally).

The six metabolic-hemodynamic parameter values for each internal participant are reported in Supplementary Table S1, Panel C. Agreement with the empirical parameter-specific ranges reported in \cite{zhang2026pmbnn} varies from 37.50\% to 100\% internally and from 21.21\% to 100\% externally.

\subsection*{3.3 Cross-module error localization}

Controlled substitutions suggest that Module 1 is the main recoverable source of external HR estimation error, while the downstream Module 2--3 combination achieves substantially lower error with activity-MET inputs. Internally, the current wrist-driven pipeline (I0) yields median HR MAE of 7.0 bpm (Fig. 2a). Protocol intensity with the unchanged wrist-estimated proxy (I1), the pelvis-and-thigh proxy (I2), or the activity-MET-derived observation (I3) yields 7.0, 7.6, and 4.9 bpm, respectively. Measured VO\textsubscript{2} supplied directly to Module 3 (I4) yields 5.0 bpm. Holm-adjusted comparisons against I0 use four internal contrasts (I1: \(p_{\mathrm{H}} = 0.3906\); I2: \(p_{\mathrm{H}} = 0.6406\); I3: \(p_{\mathrm{H}} = 0.1641\); I4: \(p_{\mathrm{H}} = 0.1562\)).

Externally, replacing Module 1's estimated intensity and metabolic proxy with activity-MET references (E1) reduces median HR MAE from 13.8 to 5.1 bpm (\(p_{\mathrm{H}} < 0.001\); Fig. 2b). The median within-person reduction is 8.5 bpm (95\% bootstrap interval 6.9--9.5). Supplying MET-derived VO\textsubscript{2} directly to Module 3 (E2), bypassing Module 2, yields a median MAE of 6.4 bpm. Supplementary Table S4 summarizes the five internal and three external variants.

Among the eight direct MET-to-HR benchmarks, CNN--LSTM achieves the lowest median MAE (4.0 bpm), followed by HGB (4.8 bpm) and ResNet-34 (5.0 bpm). The MET-substituted pipeline (E1)'s median MAE of 5.1 bpm is significantly higher than that of CNN--LSTM (\(p_{\mathrm{H}} < 0.001\)), with a median paired difference of 0.9 bpm (95\% bootstrap interval 0.6--1.4). However, E1's MAE does not differ significantly from that of HGB or any of the three ResNet models (all \(p_{\mathrm{H}} \geq 0.558\)), and is significantly lower than that of ridge regression, Extra Trees, and MLP (all \(p_{\mathrm{H}} < 0.001\); Supplementary Table S5). Thus, replacing Module 1's outputs substantially reduces external HR error and outperforms the pipeline's core deep learning component MLP.

\begin{figure*}[!tp]\centering

\includegraphics[width=.82\textwidth]{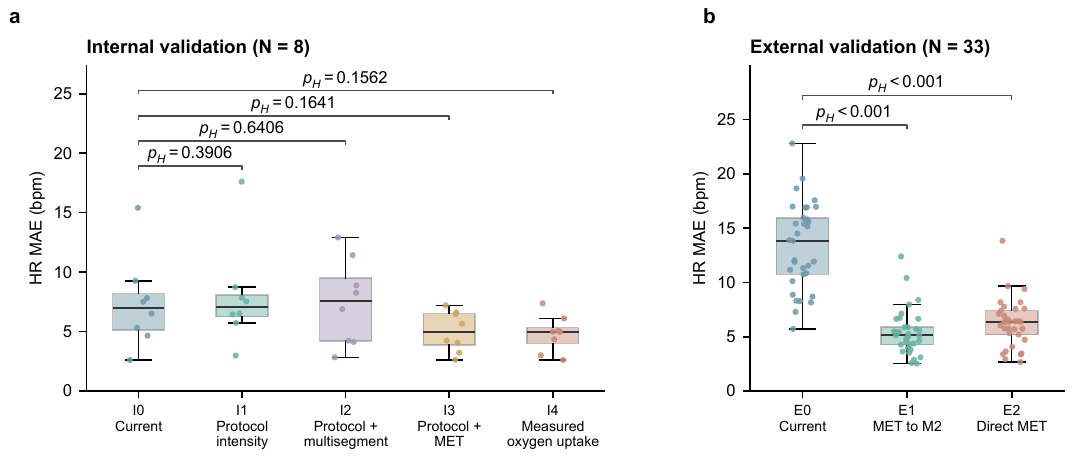}

\vspace{3pt}

{\footnotesize\noindent \emph{Figure 2. Controlled localization of HR estimation error. (a) Internal validation: the current pipeline with LOSO wrist-estimated intensity and metabolic proxy (I0); protocol intensity supplied to Module 2 with the same wrist-estimated proxy as I0 (I1); protocol intensity and a metabolic proxy calculated directly from measured pelvis and bilateral-thigh IMUs supplied to Module 2 (I2); the same protocol intensity as I2 and an activity-MET-derived metabolic observation supplied to Module 2 (I3); and measured oxygen uptake supplied directly to Module 3, bypassing Modules 1 and 2 (I4; N=8). (b) External validation: the current pipeline (E0); activity-MET-derived intensity and metabolic observation supplied to Module 2 (E1); and MET-derived oxygen uptake supplied directly to Module 3 (E2; N=33). Boxes show medians and interquartile ranges; whiskers extend to 1.5 times the interquartile range. All person-level points are shown. Annotated \(p_{\mathrm{H}}\) values are Holm-adjusted across four internal or two external comparisons against the respective current pipeline. HR: heart rate; MAE: mean absolute error; MET: metabolic equivalent of task.}\par}\vspace{3pt}

\end{figure*}

\section*{4 Discussion}

This study advances a physiology-centred pipeline to personalized, activity-conditioned HR estimation by connecting wearable motion sensing with explicit metabolic and cardiorespiratory representations. Most importantly, our pipeline contributes high interpretability in providing wrist-motion-only-based activity-induced metabolic insights during daily-life monitoring. Meanwhile, our pipeline achieves physiologically plausible HR estimation and matches the internal median accuracy of the core MLP component (7.0 bpm) in our internal dataset, though sequence benchmarks attain lower median errors. Although external validation on public datasets reveals higher error than the data-driven benchmarks, providing an activity-based metabolic reference substantially narrows the error and even outperforms most benchmarks, identifying the metabolic demand estimation as the most essential point to improve this pipeline.

\subsection*{4.1 HR prediction and physiological information in the intermediate outputs }

Wrist2HR-Twin provides a quantitative physiological account of how estimated activity demand relates to an individual's HR response, achieving an internal median HR MAE of 7.0 bpm (\(r = 0.86\)) on par with a direct MLP while maintaining strong coupling with measured VO\textsubscript{2} (\(\rho_{\mathrm{s}} = 0.806\)). Its principal contribution is the explicit, testable cascade linking motion, metabolic demand, oxygen uptake, and cardiovascular dynamics, as demonstrated externally where activity-MET substitution lowers HR MAE from 13.8 to 5.1 bpm (\(p_{\mathrm{H}} < 0.001\)) and retaining Module 2's gas-exchange model improves upon bypassing it (5.1 vs. 6.4 bpm). Through this structure, the intermediate estimates give a physiological digital twin direct access to cardiorespiratory quantities usually hidden from wrist monitoring---specifically activity intensity (68--89\% internal accuracy), VO\textsubscript{2} dynamics (median MAE 3.41 mL/s, \(r = 0.87\)), and individualized metabolic-hemodynamic parameters (\(\lambda_1\)--\(\lambda_6\)). By linking oxygen uptake and gas exchange to these personalized cardiovascular parameters, Wrist2HR-Twin establishes a mechanistic basis for separating whether an elevated HR during a familiar task stems from a greater oxygen cost or a different circulatory response at comparable demand, providing transparent physiological interpretability across diverse daily activities.

Wrist2HR-Twin successfully generalizes hybrid physiological HR estimation from single-exercise running to mixed daily-life activities, achieving accuracy comparable to running-specific benchmarks reported in previous studies \cite{nazaret2023personalized,gahtan2025labtowrist} while maintaining a modular, upgradable architecture. Specifically, across diverse everyday behaviors, our pipeline achieves an internal median HR MAE of 7.0 bpm (and 5.1 bpm externally with MET inputs), matching the 6.1 bpm error reported for Apple's running-only model driven by speed, cadence, and workout history \cite{nazaret2023personalized}. While Gahtan et al. achieved a lower error (2.8 bpm) during running with measured HR provided at the start of each prediction window \cite{gahtan2025labtowrist}, relying on measured HR for initialization undermines both the conceptual purpose and practical robustness of daily-life baseline modeling. Conceptually, a physiological digital twin requires an independent, movement-driven reference baseline rather than an autoregressive forecast anchored to the user's current HR. Seeding the model with measured HR allows non-metabolic perturbations, such as emotional stress, fatigue, or early pathology, to leak into the predicted baseline and mask the very anomalies the twin is designed to detect. Practically, free-living routines lack discrete workout start points, and wrist optical PPG signals are prone to motion artifacts and battery-driven duty cycling. Wrist2HR-Twin operates purely from wrist motion avoids propagating noisy or missing optical readings and enables continuous baseline inference even when PPG sensing is intermittent. Crucially, exposing sequential metabolic and cardiorespiratory states creates a defined interface at the entry to Module 2, allowing future improvements in activity sensing to upgrade metabolic inputs without retraining the personalized cardiovascular model \cite{katsoulakis2024digital,tang2024roadmap}.

Wrist2HR-Twin's second- and third-tier outputs establish a multi-scale mechanistic framework for candidate digital biomarkers, yet their frequent excursions outside published physiological bounds reveal fundamental state-observability and parameter-identifiability challenges that must be addressed before clinical translation. At the second tier, metabolic demand and VO\textsubscript{2} contextualize HR during repeated tasks, enabling clinicians to separate changes in task oxygen cost from altered circulatory efficiency at comparable metabolic load. At the third tier, activity intensity, gas-exchange states, and personalized metabolic-hemodynamic parameters detail how ventilatory, tissue oxygen-extraction, and hemodynamic mechanisms adapt during rehabilitation or disease progression. However, while VO\textsubscript{2} estimates largely remained within physiological limits, individual VO\textsubscript{2} fidelity varied substantially and deeper third-tier readouts frequently breached published reference ranges \cite{que2026pmekf,zhang2026pmbnn}, most notably mixed-venous blood-gas states (\(<\)17\% compliance) and several metabolic-hemodynamic parameters that saturated against optimization bounds. These out-of-range excursions reflect weak system observability when inferring multiple unmeasured internal states from a noisy kinematic proxy and scalar HR-only personalized training: distinct combinations of stroke-volume, vascular-resistance, and metabolic-hemodynamic parameters can compensate for one another to reproduce external HR trajectories despite physiologically implausible internal states. Furthermore, holding HR (70 bpm) and respiratory quotient (0.8) constant in Module 2 forces unmodeled autonomic and substrate-utilization dynamics to be absorbed into artificial shifts in alveolar and mixed-venous gas concentrations. Consequently, mathematical parameter identifiability and test--retest repeatability, which strengthened through tighter physiological regularization or multi-signal personalized training, are strict prerequisites before longitudinal shifts in these intermediate readouts can be interpreted as reliable digital biomarkers. Together, once stabilized, these hierarchical outputs support a physiological digital twin that tracks both daily-life HR responses and their underlying mechanistic drivers.

\subsection*{4.2 From wrist kinematics to whole-body metabolic demand }

The controlled substitutions in the error location indicate that the physiological pipeline benefits from an input that captures the metabolic meaning of an activity. This makes the conversion from movement to metabolic demand a central development priority. Activity-derived MET values provide metabolic cost information about the whole task, including effort that may be poorly represented by wrist movement. Their benefit motivates a more explicit account of how the observed motion relates to the metabolic energy required to perform that task.

Mechanical motion provides an incomplete description of metabolic cost. Segment velocities describe kinetic energy, whereas estimating mechanical work and power requires information about forces and their action over time. The metabolic cost of producing that work also depends on muscular efficiency, load and the muscles involved. Sustaining a posture or holding a load can require energy despite little visible movement. A proxy constructed from segmental kinetic energy therefore captures one component of physical activity, while the oxygen requirement reflects the broader energetic cost of generating and sustaining it. This helps explain why adding measurements from the pelvis and thighs alone may yield limited improvement without a better mechanical-to-metabolic conversion.

Wrist placement makes the reconstruction of whole-body effort particularly difficult. The observed divergence between wrist-motion magnitude and HR across activity intensities illustrates how arm movement changes its meaning with the task. A mapping learned during household activities and cycling encounters different arm--leg coordination during running or rope jumping. Differences in sensor orientation, gravity removal and signal scaling can further alter the apparent motion supplied to that mapping. Improving generalization therefore requires both consistent signal processing and a representation of movement that retains its physical meaning across activities and devices.

Future development can address two connected stages. The first concerns the reconstruction of whole-body kinematics from wrist signals. Our current data-driven mapping uses a proxy derived from pelvis and thigh motion as supervision. Extending this approach to explicitly estimate centre-of-mass motion, as described in our previous work \cite{que2026com}, and representative segment kinematics would provide a physical description of the movement underlying the proxy. Synchronized multisegment measurements across activities can establish which aspects of whole-body motion are recoverable from the wrist and how activity context improves that reconstruction. The second stage concerns the conversion of those kinematics into metabolic demand. Estimating mechanical work and power requires the reconstructed motion to be related to forces, external loads and their changes over time. A subsequent metabolic model can account for the energy cost of producing that work, including task-dependent efficiency and sustained muscular effort. Known mechanical workloads and simultaneous calorimetry can evaluate these two steps separately. The resulting demand estimate can then drive PM-EKF oxygen uptake estimation and personalized HR prediction. This development would connect wrist sensing to expected HR through an explicit sequence of whole-body motion, mechanical work, metabolic demand and physiological response.

\subsection*{4.3 Clinical relevance of an activity-conditioned HR reference and candidate digital biomarkers}

Although Wrist2HR-Twin has not yet undergone clinical validation, once validated in clinical cohorts, its overarching potential is to enable continuous, context-aware cardiovascular monitoring in daily life by pairing overt HR anomaly detection with mechanistic physiological attribution. While workload-related HR responses carry established prognostic value in episodic clinical exercise testing \cite{vivekananthan2003heart,leeper2007prognostic,sarma2020mechanisms}, translating this principle to passive home monitoring requires continuously accounting for fluctuations in habitual physical demand \cite{bowman2021physiology,vandeven2025adjustment,chen2025hrperstep}. At the first tier, benchmarking observed wearable HR against the personalized, activity-conditioned expected trajectory establishes a dynamic baseline during routine free-living behaviors: sustained upward deviations from expected HR could flag early deconditioning, acute illness, or emerging autonomic and cardiovascular dysfunction \cite{vandeven2025adjustment,chen2025hrperstep}. Where wrist kinematics alone remain ambiguous across complex tasks, coupling wearable sensing with established activity-recognition frameworks offers a practical pathway to preserve reliable expected-HR references while exposing downstream hidden cardiorespiratory states for clinical review \cite{ahmadi2026propass}.

Once a longitudinal HR shift or unexplained deviation is detected, evaluating whether it aligns with or diverges from hidden second- and third-tier states would allow clinicians to pinpoint its underlying physiological origin, offering a concrete basis for tracking within-person trajectories of functional recovery or declining cardiovascular reserve over time. If an individual exhibits an attenuated HR elevation during a habitual daily walk, a concurrent drop in estimated VO\textsubscript{2} indicates improved movement economy and lower metabolic task cost, whereas a smaller HR rise at an unchanged VO\textsubscript{2} points directly to enhanced cardiovascular efficiency or autonomic recovery. Conversely, an exaggerated HR elevation at comparable estimated VO\textsubscript{2} differentiates circulatory strain or chronotropic stress from simply performing an activity more vigorously. At the third tier, assessing whether longitudinal shifts in the individualized parameters linking VO\textsubscript{2}, stroke volume, and peripheral resistance accompany these HR trends \cite{zhang2026pmbnn} could further distinguish central cardiac adaptations from peripheral vascular changes during remote patient monitoring. Realizing this clinical potential requires targeted technical development and validation prior to patient deployment, specifically advancing whole-body metabolic demand estimation from wrist kinematics, establishing the test--retest repeatability and physiological agreement of intermediate states against independent gold-standard measurements, and verifying longitudinal baseline stability across larger, clinically diverse populations.

\subsection*{4.4 Limitations and future directions}

Several limitations of this study should be noted, each pointing to clear directions for future work. First, the small internal sample size (n = 8) provided limited statistical power for the adjusted benchmark comparisons. Although the direct MLP and our proposed pipeline achieved the same median MAE internally while ResNet-50 yielded a lower median, the paired differences were imprecisely estimated, leaving the true magnitude of the accuracy gap uncertain. Moreover, both validation cohorts consisted exclusively of healthy participants, and cross-device variability was not isolated within individuals. Future work should therefore recruit larger, more diverse cohorts spanning varying fitness levels and cardiovascular conditions, while having participants repeat identical activities across multiple devices to disentangle sensor transfer effects from true physiological variations.

Second, our evaluation setup reflects within-session personalized training rather than strict longitudinal generalization. Specifically, whereas Module 1 was evaluated on a held-out participant internally and transferred directly to the external cohorts, Module 3 and the direct benchmarks were calibrated on each participant's own HR using activity types that recurred in the later test segments. In addition, certain preprocessing steps utilized the complete unlabeled recording, and adjacent windows could share overlapping samples across split boundaries. To rigorously establish how well an individualized reference persists across days and novel behaviors without boundary leakage, future validation should test a frozen personalized training on separate follow-up visits, include unseen activity types, enforce strictly causal preprocessing, and insert a temporal gap at every split boundary.

Third, the external recordings lacked ground-truth VO\textsubscript{2} measurements and instead relied on activity-specific MET values, which represent typical population-level task costs rather than individual metabolic expenditure. Consequently, agreement between recalibrated HR and METs cannot confirm how accurately individual oxygen uptake was estimated, nor did our protocol capture how day-to-day confounders, such as posture, medication, or illness, shift the HR--workload relationship over time. Addressing this requires a repeated-session study that simultaneously measures both HR and gold-standard VO\textsubscript{2}, retains a fixed reference personalized training, and systematically documents these physiological confounders. Such a design will enable investigators to quantify baseline drift and false-alert rates before considering longitudinal deployment.

\section*{5 Conclusion}

Wrist2HR-Twin extends hybrid physiological modelling from running-focused applications to personalized HR estimation across daily activities. Its contribution is an integrated physiology-centered framework with three tiers of output: expected HR, metabolic demand and oxygen uptake, and mechanistic readouts comprising activity intensity, gas-exchange states and six cardiovascular parameters. The pipeline reached acceptable median HR error in the internal validation, while achieving higher error externally. Supplying activity-based metabolic references substantially improves its accuracy, identifying the conversion from wrist motion to whole-body metabolic demand as a central development priority. Future work should connect reconstructed whole-body kinematics to mechanical work and power, then to metabolic demand through a dedicated, experimentally validated model. Together, the three-tier outputs provide a basis for developing a physiological digital twin that tracks individual responses to daily activity and supports investigation of intermediate physiological states and parameters as future candidate digital biomarkers.

\begingroup\footnotesize
\nocite{hori2012heart,karniadakis2021physics}
\bibliographystyle{IEEEtran}
\bibliography{main}

@IEEEtranBSTCTL{IEEEcontrol,
  CTLuse_forced_etal = {yes},
  CTLmax_names_forced_etal = {6},
  CTLnames_show_etal = {1}
}

@article{hori2012heart,
  author        = {Hori, Masatsugu and Okamoto, Hiroshi},
  title         = {Heart rate as a target of treatment of chronic heart failure},
  journal       = {J. Cardiol.},
  year          = {2012},
  volume        = {60},
  number        = {2},
  pages         = {86--90},
  doi           = {10.1016/j.jjcc.2012.06.013},
  note          = {doi: \doi{10.1016/j.jjcc.2012.06.013}}
}

@article{vivekananthan2003heart,
  author        = {Vivekananthan, Deepak P and Blackstone, Eugene H and Pothier, Claire E and Lauer, Michael S},
  title         = {Heart rate recovery after exercise is a predictor of mortality, independent of the angiographic severity of coronary disease},
  journal       = {J. Amer. Coll. Cardiol.},
  year          = {2003},
  volume        = {42},
  number        = {5},
  pages         = {831--838},
  doi           = {10.1016/s0735-1097(03)00833-7},
  note          = {doi: \doi{10.1016/s0735-1097(03)00833-7}}
}

@article{leeper2007prognostic,
  author        = {Leeper, Nicholas J. and Dewey, Frederick E. and Ashley, Euan A. and Sandri, Marcus and Tan, Swee Yaw and Hadley, David and Myers, Jonathan and Froelicher, Victor},
  title         = {Prognostic Value of Heart Rate Increase at Onset of Exercise Testing},
  journal       = {Circulation},
  year          = {2007},
  volume        = {115},
  number        = {4},
  pages         = {468--474},
  doi           = {10.1161/circulationaha.106.666388},
  note          = {doi: \doi{10.1161/circulationaha.106.666388}}
}

@article{sarma2020mechanisms,
  author        = {Sarma, Satyam and Stoller, Douglas and Hendrix, Joseph and Howden, Erin and Lawley, Justin and Livingston, Sheryl and Adams-Huet, Beverley and Holmes, Courtney and Goldstein, David S. and Levine, Benjamin D.},
  title         = {Mechanisms of Chronotropic Incompetence in Heart Failure With Preserved Ejection Fraction},
  journal       = {Circ. Heart Fail.},
  year          = {2020},
  volume        = {13},
  number        = {3},
  eid           = {e006331},
  doi           = {10.1161/circheartfailure.119.006331},
  note          = {Art. no. e006331, doi: \doi{10.1161/circheartfailure.119.006331}}
}

@article{celik2023fusion,
  author        = {Celik, Yunus and Godfrey, Alan},
  title         = {Bringing it all together: Wearable data fusion},
  journal       = {npj Digit. Med.},
  year          = {2023},
  volume        = {6},
  number        = {1},
  eid           = {149},
  doi           = {10.1038/s41746-023-00897-6},
  note          = {Art. no. 149, doi: \doi{10.1038/s41746-023-00897-6}}
}

@article{quer2020variability,
  author        = {Quer, Giorgio and Gouda, Pishoy and Galarnyk, Michael and Topol, Eric J. and Steinhubl, Steven R.},
  title         = {Inter- and intraindividual variability in daily resting heart rate and its associations with age, sex, sleep, {BMI}, and time of year: Retrospective, longitudinal cohort study of 92,457 adults},
  journal       = {PLOS ONE},
  year          = {2020},
  volume        = {15},
  number        = {2},
  eid           = {e0227709},
  doi           = {10.1371/journal.pone.0227709},
  note          = {Art. no. e0227709, doi: \doi{10.1371/journal.pone.0227709}}
}

@article{temko2017accurate,
  author        = {Temko, Andriy},
  title         = {Accurate Heart Rate Monitoring During Physical Exercises Using {PPG}},
  journal       = {IEEE Trans. Biomed. Eng.},
  year          = {2017},
  volume        = {64},
  number        = {9},
  pages         = {2016--2024},
  doi           = {10.1109/tbme.2017.2676243},
  note          = {doi: \doi{10.1109/tbme.2017.2676243}}
}

@article{reiss2019deepppg,
  author        = {Reiss, Attila and Indlekofer, Ina and Schmidt, Philip and Van Laerhoven, Kristof},
  title         = {Deep {PPG}: Large-Scale Heart Rate Estimation with Convolutional Neural Networks},
  journal       = {Sensors},
  year          = {2019},
  volume        = {19},
  number        = {14},
  eid           = {3079},
  doi           = {10.3390/s19143079},
  note          = {Art. no. 3079, doi: \doi{10.3390/s19143079}}
}

@article{katsoulakis2024digital,
  author        = {Katsoulakis, Evangelia and Wang, Qi and Wu, Huanmei and Shahriyari, Leili and Fletcher, Richard and Liu, Jinwei and Achenie, Luke and Liu, Hongfang and Jackson, Pamela and Xiao, Ying and Syeda-Mahmood, Tanveer and Tuli, Richard and Deng, Jun},
  title         = {Digital twins for health: a scoping review},
  journal       = {npj Digit. Med.},
  year          = {2024},
  volume        = {7},
  number        = {1},
  eid           = {77},
  doi           = {10.1038/s41746-024-01073-0},
  note          = {Art. no. 77, doi: \doi{10.1038/s41746-024-01073-0}}
}

@article{tang2024roadmap,
  author        = {Tang, Chenyu and Yi, Wentian and Occhipinti, Edoardo and Dai, Yanning and Gao, Shuo and Occhipinti, Luigi G.},
  title         = {A roadmap for the development of human body digital twins},
  journal       = {Nat. Rev. Electr. Eng.},
  year          = {2024},
  volume        = {1},
  number        = {3},
  pages         = {199--207},
  doi           = {10.1038/s44287-024-00025-w},
  note          = {doi: \doi{10.1038/s44287-024-00025-w}}
}

@article{magosso2002cardiovascular,
  author        = {Magosso, E. and Ursino, M.},
  title         = {Cardiovascular response to dynamic aerobic exercise: A mathematical model},
  journal       = {Med. Biol. Eng. Comput.},
  year          = {2002},
  volume        = {40},
  number        = {6},
  pages         = {660--674},
  doi           = {10.1007/bf02345305},
  note          = {doi: \doi{10.1007/bf02345305}}
}

@article{fresiello2016model,
  author        = {Fresiello, Libera and Meyns, Bart and Di Molfetta, Arianna and Ferrari, Gianfranco},
  title         = {A Model of the Cardiorespiratory Response to Aerobic Exercise in Healthy and Heart Failure Conditions},
  journal       = {Front. Physiol.},
  year          = {2016},
  volume        = {7},
  eid           = {189},
  doi           = {10.3389/fphys.2016.00189},
  note          = {Art. no. 189, doi: \doi{10.3389/fphys.2016.00189}}
}

@article{karniadakis2021physics,
  author        = {Karniadakis, George Em and Kevrekidis, Ioannis G. and Lu, Lu and Perdikaris, Paris and Wang, Sifan and Yang, Liu},
  title         = {Physics-informed machine learning},
  journal       = {Nat. Rev. Phys.},
  year          = {2021},
  volume        = {3},
  number        = {6},
  pages         = {422--440},
  doi           = {10.1038/s42254-021-00314-5},
  note          = {doi: \doi{10.1038/s42254-021-00314-5}}
}

@misc{que2026pmekf,
  author        = {Que, Shuhao and Poelarends, Remco and Breschi, Valentina and Wang, Ying},
  title         = {{PM-EKF}: A physiological model-based extended Kalman filter for daily-life physical activity energy expenditure estimation},
  howpublished  = {arXiv:2604.26803},
  year          = {2026},
  eprint        = {2604.26803},
  archivePrefix = {arXiv},
  doi           = {10.48550/arXiv.2604.26803},
  note          = {doi: \doi{10.48550/arXiv.2604.26803}}
}

@article{zhang2026pmbnn,
  author        = {Zhang, Yaowen and Fresiello, Libera and Veltink, Peter H. and Donker, Dirk W. and Wang, Ying},
  title         = {Physiological-model-based neural network for modeling the metabolic--heart rate relationship during physical activities},
  journal       = {Comput. Methods Programs Biomed.},
  year          = {2026},
  volume        = {277},
  eid           = {109240},
  doi           = {10.1016/j.cmpb.2026.109240},
  note          = {Art. no. 109240, doi: \doi{10.1016/j.cmpb.2026.109240}}
}

@article{nandi2024inertial,
  author        = {Nandi, Purab and Anupama, K. R and Agarwal, Himanish and Patel, Kishan and Bang, Vedant and Bharat, Manan and Guru, Madhen Vyas},
  title         = {Inertial measurement and heart-rate sensor-based dataset for geriatric fall detection using custom built wrist-worn device},
  journal       = {Data Brief},
  year          = {2024},
  volume        = {52},
  eid           = {109812},
  doi           = {10.1016/j.dib.2023.109812},
  note          = {Art. no. 109812, doi: \doi{10.1016/j.dib.2023.109812}}
}

@inproceedings{reiss2012introducing,
  author        = {Reiss, Attila and Stricker, Didier},
  title         = {Introducing a New Benchmarked Dataset for Activity Monitoring},
  booktitle     = {Proc. 16th Int. Symp. Wearable Comput. (ISWC)},
  year          = {2012},
  pages         = {108--109},
  doi           = {10.1109/iswc.2012.13},
  note          = {doi: \doi{10.1109/iswc.2012.13}}
}

@inproceedings{mcconville2018online,
  author        = {McConville, Ryan and Archer, Gareth and Craddock, Ian and ter Horst, Herman and Piechocki, Robert and Pope, James and Santos-Rodriguez, Raul},
  title         = {Online heart rate prediction using acceleration from a wrist worn wearable},
  booktitle     = {Proc. KDD Workshop Mach. Learn. Med. Healthcare},
  year          = {2018},
  doi           = {10.48550/arXiv.1807.04667},
  eprint        = {1807.04667},
  archivePrefix = {arXiv},
  note          = {arXiv:1807.04667, doi: \doi{10.48550/arXiv.1807.04667}}
}

@article{pacheco2024learning,
  author        = {Pacheco, Andre G. C. and Cabello, Frank A. C. and Rodrigues, Paula G. and Miraldo, Desiree C. and Fioravanti, Vanessa B. O. and Lima, Rafael G. and Pinto, Paula R. and Fonoff, Adriana M. O. and Penatti, Ot{\'{a}}vio A. B.},
  title         = {Learning to Estimate Heart Rate From Accelerometer and User's Demographics During Physical Exercises},
  journal       = {IEEE J. Biomed. Health Inform.},
  year          = {2024},
  volume        = {28},
  number        = {9},
  pages         = {5092--5102},
  doi           = {10.1109/jbhi.2023.3251742},
  note          = {doi: \doi{10.1109/jbhi.2023.3251742}}
}

@article{hoerl1970ridge,
  author        = {Hoerl, Arthur E. and Kennard, Robert W.},
  title         = {Ridge Regression: Biased Estimation for Nonorthogonal Problems},
  journal       = {Technometrics},
  year          = {1970},
  volume        = {12},
  number        = {1},
  pages         = {55--67},
  doi           = {10.1080/00401706.1970.10488634},
  note          = {doi: \doi{10.1080/00401706.1970.10488634}}
}

@article{geurts2006extremely,
  author        = {Geurts, Pierre and Ernst, Damien and Wehenkel, Louis},
  title         = {Extremely randomized trees},
  journal       = {Mach. Learn.},
  year          = {2006},
  volume        = {63},
  number        = {1},
  pages         = {3--42},
  doi           = {10.1007/s10994-006-6226-1},
  note          = {doi: \doi{10.1007/s10994-006-6226-1}}
}

@article{friedman2001greedy,
  author        = {Friedman, Jerome H.},
  title         = {Greedy function approximation: A gradient boosting machine},
  journal       = {Ann. Statist.},
  year          = {2001},
  volume        = {29},
  number        = {5},
  pages         = {1189--1232},
  doi           = {10.1214/aos/1013203451},
  note          = {doi: \doi{10.1214/aos/1013203451}}
}

@inproceedings{he2016deep,
  author        = {He, Kaiming and Zhang, Xiangyu and Ren, Shaoqing and Sun, Jian},
  title         = {Deep Residual Learning for Image Recognition},
  booktitle     = {Proc. IEEE Conf. Comput. Vis. Pattern Recognit. (CVPR)},
  year          = {2016},
  pages         = {770--778},
  doi           = {10.1109/cvpr.2016.90},
  note          = {doi: \doi{10.1109/cvpr.2016.90}}
}

@article{fawaz2019deep,
  author        = {Ismail Fawaz, Hassan and Forestier, Germain and Weber, Jonathan and Idoumghar, Lhassane and Muller, Pierre-Alain},
  title         = {Deep learning for time series classification: a review},
  journal       = {Data Min. Knowl. Discov.},
  year          = {2019},
  volume        = {33},
  number        = {4},
  pages         = {917--963},
  doi           = {10.1007/s10618-019-00619-1},
  note          = {doi: \doi{10.1007/s10618-019-00619-1}}
}

@article{wilkosz2021multiheaded,
  author        = {Wilkosz, Micha{\l} and Szcz{\k{e}}sna, Agnieszka},
  title         = {Multi-Headed {Conv-LSTM} Network for Heart Rate Estimation during Daily Living Activities},
  journal       = {Sensors},
  year          = {2021},
  volume        = {21},
  number        = {15},
  eid           = {5212},
  doi           = {10.3390/s21155212},
  note          = {Art. no. 5212, doi: \doi{10.3390/s21155212}}
}

@article{cudejko2022validity,
  author        = {Cudejko, Tomasz and Button, Kate and Al-Amri, Mohammad},
  title         = {Validity and reliability of accelerations and orientations measured using wearable sensors during functional activities},
  journal       = {Sci. Rep.},
  year          = {2022},
  volume        = {12},
  number        = {1},
  eid           = {14619},
  doi           = {10.1038/s41598-022-18845-x},
  note          = {Art. no. 14619, doi: \doi{10.1038/s41598-022-18845-x}}
}

@article{escrivaes2025ecg,
  author        = {Escriv{\~{a}}es, In{\^{e}}s and Lopes, Diogo and Vila{\c{c}}a, Jo{\~{a}}o L. and Varela-Lema, Leonor and Morais, Pedro},
  title         = {Evaluation of {ECG} Waveform Accuracy in the {CardioBAN} Wearable Device: An Initial Analysis},
  journal       = {Appl. Sci.},
  year          = {2025},
  volume        = {15},
  number        = {24},
  eid           = {13143},
  doi           = {10.3390/app152413143},
  note          = {Art. no. 13143, doi: \doi{10.3390/app152413143}}
}

@article{deblois2021cosmed,
  author        = {DeBlois, Jacob P. and White, Lindsey E. and Barreira, Tiago V.},
  title         = {Reliability and validity of the {COSMED K5} portable metabolic system during walking},
  journal       = {Eur. J. Appl. Physiol.},
  year          = {2021},
  volume        = {121},
  number        = {1},
  pages         = {209--217},
  doi           = {10.1007/s00421-020-04514-2},
  note          = {doi: \doi{10.1007/s00421-020-04514-2}}
}

@article{vanesch2025camera,
  author        = {van Esch, Rik J. C. and Cramer, Iris C. and Verstappen, Cindy and Kloeze, Carla and Bouwman, R. Arthur and Dekker, Lukas and Montenij, Leon and Bergmans, Jan and Stuijk, Sander and Zinger, Svitlana},
  title         = {Camera-Based Continuous Heart and Respiration Rate Monitoring in the {ICU}},
  journal       = {Appl. Sci.},
  year          = {2025},
  volume        = {15},
  number        = {7},
  eid           = {3422},
  doi           = {10.3390/app15073422},
  note          = {Art. no. 3422, doi: \doi{10.3390/app15073422}}
}

@article{jette1990metabolic,
  author        = {Jett{\'{e}}, M. and Sidney, K. and Bl{\"{u}}mchen, G.},
  title         = {Metabolic equivalents ({METS}) in exercise testing, exercise prescription, and evaluation of functional capacity},
  journal       = {Clin. Cardiol.},
  year          = {1990},
  volume        = {13},
  number        = {8},
  pages         = {555--565},
  doi           = {10.1002/clc.4960130809},
  note          = {doi: \doi{10.1002/clc.4960130809}}
}

@article{zakynthinaki2015kinetics,
  author        = {Zakynthinaki, Maria S.},
  title         = {Modelling Heart Rate Kinetics},
  journal       = {PLOS ONE},
  year          = {2015},
  volume        = {10},
  number        = {4},
  eid           = {e0118263},
  doi           = {10.1371/journal.pone.0118263},
  note          = {Art. no. e0118263, doi: \doi{10.1371/journal.pone.0118263}}
}

@article{nazaret2023personalized,
  author        = {Nazaret, Achille and Tonekaboni, Sana and Darnell, Gregory and Ren, Shirley You and Sapiro, Guillermo and Miller, Andrew C.},
  title         = {Modeling personalized heart rate response to exercise and environmental factors with wearables data},
  journal       = {npj Digit. Med.},
  year          = {2023},
  volume        = {6},
  number        = {1},
  eid           = {207},
  doi           = {10.1038/s41746-023-00926-4},
  note          = {Art. no. 207, doi: \doi{10.1038/s41746-023-00926-4}}
}

@inproceedings{gahtan2025labtowrist,
  author        = {Gahtan, Barak and Vedula, Sanketh and Samuelly Leichtag, Gil and Kodesh, Einat and Bronstein, Alex},
  title         = {From Lab to Wrist: Bridging Metabolic Monitoring and Consumer Wearables for Heart Rate and Oxygen Consumption Modeling},
  booktitle     = {Proc. 27th Int. Conf. Multimodal Interact. (ICMI)},
  year          = {2025},
  pages         = {60--77},
  doi           = {10.1145/3716553.3750815},
  note          = {doi: \doi{10.1145/3716553.3750815}}
}

@article{tanade2024digital,
  author        = {Tanade, Cyrus and Khan, Nusrat Sadia and Rakestraw, Emily and Ladd, William D. and Draeger, Erik W. and Randles, Amanda},
  title         = {Establishing the longitudinal hemodynamic mapping framework for wearable-driven coronary digital twins},
  journal       = {npj Digit. Med.},
  year          = {2024},
  volume        = {7},
  number        = {1},
  eid           = {236},
  doi           = {10.1038/s41746-024-01216-3},
  note          = {Art. no. 236, doi: \doi{10.1038/s41746-024-01216-3}}
}

@article{kaetheeswaran2026heartwatch,
  author        = {Kaetheeswaran, Jathushan and Ma, Boyi and Abedi, Ali and Khan, Shehroz S. and Lankarany, Milad},
  title         = {{HEART-Watch}: A multimodal physiological dataset from a {Google Pixel Watch} across different physical states},
  journal       = {PLOS Digit. Health},
  year          = {2026},
  volume        = {5},
  number        = {8},
  eid           = {e0001647},
  doi           = {10.1371/journal.pdig.0001647},
  note          = {Art. no. e0001647, doi: \doi{10.1371/journal.pdig.0001647}}
}

@article{ahmadi2026propass,
  author        = {Ahmadi, Matthew N. and Koemel, Nicholas and Biswas, Raaj and Holtermann, Andreas and Koster, Annemarie and Atkins, Andrew and Pulsford, Richard and del Pozo Cruz, Borja and Rangul, Vegar and Mitchell, John and Blodgett, Joanna and Hettiarachchi, Pasan and Svartengren, Magnus and Granat, Malcolm and Clark, Bronwyn and Hamer, Mark and Stamatakis, Emmanuel},
  title         = {Development and evaluation of wrist- and thigh-worn accelerometer algorithms using self-training machine learning models for classification of activity type and posture: towards device placement-agnostic methods in the {ProPASS} consortium},
  journal       = {Int. J. Behav. Nutr. Phys. Act.},
  year          = {2026},
  volume        = {23},
  number        = {1},
  eid           = {68},
  doi           = {10.1186/s12966-026-01930-z},
  note          = {Art. no. 68, doi: \doi{10.1186/s12966-026-01930-z}}
}

@article{bowman2021physiology,
  author        = {Bowman, Clark and Huang, Yitong and Walch, Olivia J. and Fang, Yu and Frank, Elena and Tyler, Jonathan and Mayer, Caleb and Stockbridge, Christopher and Goldstein, Cathy and Sen, Srijan and Forger, Daniel B.},
  title         = {A method for characterizing daily physiology from widely used wearables},
  journal       = {Cell Rep. Methods},
  year          = {2021},
  volume        = {1},
  number        = {4},
  eid           = {100058},
  doi           = {10.1016/j.crmeth.2021.100058},
  note          = {Art. no. 100058, doi: \doi{10.1016/j.crmeth.2021.100058}}
}

@article{vandeven2025adjustment,
  author        = {van de Ven, Sjors R. B. and Gevonden, Martin J. and Noordzij, Matthijs L. and de Geus, Eco J. C.},
  title         = {Accelerometer-based heart rate adjustment for ambulatory stress research},
  journal       = {Psychophysiology},
  year          = {2025},
  volume        = {62},
  number        = {1},
  eid           = {e14721},
  doi           = {10.1111/psyp.14721},
  note          = {Art. no. e14721, doi: \doi{10.1111/psyp.14721}}
}

@article{chen2025hrperstep,
  author        = {Chen, Zhanlin and Wang, Charles T. and Hu, Carolyn J. and Ward, Kendra and Kho, Abel and Webster, Gregory},
  title         = {Daily Heart Rate per Step: A Wearables Metric Associated With Cardiovascular Disease in a Cross-Sectional Study of the {All of Us} Research Program},
  journal       = {J. Amer. Heart Assoc.},
  year          = {2025},
  volume        = {14},
  number        = {9},
  eid           = {e036801},
  doi           = {10.1161/jaha.124.036801},
  note          = {Art. no. e036801, doi: \doi{10.1161/jaha.124.036801}}
}

@misc{que2026com,
  author        = {Que, Shuhao and Breschi, Valentina and Wang, Ying},
  title         = {Hybrid physics-{AI} framework of body center of mass dynamics from wrist-worn sensors},
  howpublished  = {arXiv:2609.12304},
  year          = {2026},
  eprint        = {2609.12304},
  archivePrefix = {arXiv},
  doi           = {10.48550/arXiv.2609.12304},
  note          = {doi: \doi{10.48550/arXiv.2609.12304}}
}
\endgroup

\clearpage

\section*{Supplementary Material}

\subsection*{S1. Module 1: Wrist Motion-Based Metabolic Demand}

\subsubsection*{Activity Intensity Estimation}

The 1-Hz input comprised total and axis-wise wrist velocity, acceleration, and angular velocity. Each signal was clipped symmetrically at its recording-specific 99.9th absolute percentile, with a minimum clipping threshold of 1. Features included the signal, absolute value, square, logarithmic magnitude, normalization by its 95th absolute percentile, first difference, and absolute first difference. Exponentially weighted summaries used spans of 3, 5, 10, 20, 45, and 90 samples; rolling mean, standard deviation, and maximum used 15, 45, and 90 samples. Percentile scaling and centred postprocessing used the complete unlabelled recording, consistent with the offline design.

The sample-level ensemble averaged three classifiers: Extra Trees (900 trees, minimum leaf size 1, square-root feature subsampling, class balancing; seed 401), random forest (650 trees, leaf size 2, square-root subsampling, class weights calculated per bootstrap sample; seed 402), and histogram gradient boosting (HGB; 450 iterations, learning rate 0.03, \(L_{2}\) penalty 0.02; seed 403). A separate Extra Trees classifier (900 trees; seed 404) used 30-s summary and spectral features. Its posterior was assigned to the constituent samples. The combined posterior was \(p_{t} = 0.55p_{t}^{\mathrm{sample}} + 0.45p_{t}^{\mathrm{window}}\); the raw class was its maximum-probability class. The fixed weighting retains sample-level changes while using within-window evidence to stabilize noisy estimates.

The transition prior was estimated only from the training participants' labels:

\[A_{ij} = \frac{N_{ij} + 70\,\mathbb{I}(i = j) + 1}{\sum_{k = 1}^{3}\lbrack N_{ik} + 70\,\mathbb{I}(i = k) + 1\rbrack},\tag{S1}\]

where \(N_{ij}\) counts transitions. Viterbi decoding maximized the posterior-plus-transition log probability. A 31-s centred rolling mode and merging of segments shorter than 20 s produced the smoothed class. This class entered subsequent modules. Protocol labels were low (sitting/resting, reading, standing, laptop survey, emptying dishwasher), moderate (mopping, shelf stacking, treadmill 3 and 5 km/h), and moderate-high (stairs, cycling at 125 W). They were operational protocol classes, not participant-specific measured-MET thresholds. External activity proportions were never used to assign primary predictions.

\subsubsection*{Metabolic proxy Estimation}

Segmental kinetic energy was calculated from pelvis (\(v_{p}\)), left-thigh (\(v_{\mathrm{lt}}\)), and right-thigh (\(v_{\mathrm{rt}}\)) total velocities:

\[E_{\mathrm{kin}} = \frac{1}{2}\lbrack m_{\mathrm{torso}}v_{p}^{2} + m_{\mathrm{leg}}v_{\mathrm{lt}}^{2} + m_{\mathrm{leg}}v_{\mathrm{rt}}^{2}\rbrack.\tag{S2}\]

Torso and single-leg mass fractions were 0.6664 and 0.1668 for males and 0.6314 and 0.1843 for females. Following the implemented PM-EKF observation convention \cite{que2026pmekf},

\[\begin{aligned}z^{\mathrm{teacher}}(t) = \frac{E_{\mathrm{kin}}(t)}{1000\,\mu(t)\,\Delta H_{O_{2}}},\\ \Delta H_{O_{2}} = 19.6\,\mathrm{kJ/L},\end{aligned}\tag{S3}\]

with \(\mu = 0.012\) for predicted moderate-high intensity and 0.060 otherwise. Kinetic energy in joules is converted to kilojoules by 1000. No separate mechanical-power estimate or high-intensity multiplier was introduced. The resulting quantity is an oxygen-equivalent surrogate applied to the filter at 1-s steps; its construction does not establish absolute oxygen-consumption-rate validity.

Internal validation used outer LOSO for both Module 1 components. Within each seven-participant training set, inner LOSO classifiers trained on six participants generated intensity probabilities and smoothed classes for proxy-regressor training and intensity-dependent teacher construction. Training inputs combined wrist features with these inner-LOSO predictions. The target was log(1+\(z^{\mathrm{teacher}}\)) after clipping the proxy to {[}0,0.12{]}. Standardization and the proxy regressor were fitted only to the seven outer-training participants. The ensemble contained an Extra Trees regressor (700 trees, minimum leaf size 1, square-root subsampling; seed 710) and HGB (420 iterations, learning rate 0.035, \(L_{2}\)=0.03; seed 711). At inference, the two outputs were inverse-transformed, averaged, clipped to {[}0,0.12{]}, and smoothed with an exponentially weighted span of 8 samples. All eight internal participants trained the externally applied regressor. For internal held-out inference, the regressor received wrist features and outer-fold classifier predictions; its estimated proxy, rather than \(z^{\mathrm{teacher}}\), entered Module 2.

\subsection*{S2. Module 2: Physiological-Model-Based Extended Kalman Filter (PM-EKF)}

The state was \(x = \lbrack P_{{A,O}_{2}},P_{{A,CO}_{2}},C_{{v,O}_{2}},C_{{v,CO}_{2}},{\dot{V}}_{A}\rbrack^{\top}\), representing alveolar partial pressures, mixed-venous concentrations, and ventilation. The transition, observation equations, and Jacobians were those of the PM-EKF \cite{que2026pmekf}. Each continuous intensity segment was initialized at the midpoint of the published class bounds, numerically \(\lbrack 100,41.5,0.145,0.61,0.08\rbrack\) (low), \(\lbrack 107.5,38,0.12,0.66,0.275\rbrack\) (moderate), or \(\lbrack 115,34,0.095,0.70,0.55\rbrack\) (moderate-high), in the original model's units. The EKF used an initial state covariance of \(P_0=0.01I_5\), a process-noise covariance of \(Q=0.01I_5\), and an observation-noise covariance of \(R=0.005I_2\). If matrix inversion failed, the filter was rerun using successive \((R_{\mathrm{diag}},Q_{\mathrm{diag}})\) pairs of \((0.01,0.01)\), \((0.02,0.02)\), \((0.05,0.05)\), and \((0.10,0.10)\). The first successful configuration was retained and recorded.

For all four Module 2 variants, the carbon-dioxide observation was 0.8 times the oxygen observation. HR remained fixed at 70 bpm. Estimated VO\textsubscript{2} was converted to mL/s.

\subsection*{S3. Module 3: Physiological-Model-Based Neural Network (PMB-NN)}

Three metabolic features were derived from the estimated VO\textsubscript{2} time series: the current VO\textsubscript{2} value, its first temporal difference, and its exponentially weighted moving average with a span of 20 samples. These features were standardized on personalized training rows and entered a 3\ensuremath{\rightarrow}64\ensuremath{\rightarrow}64\ensuremath{\rightarrow}1 network with tanh hidden activations. For numerical oxygen uptake \(q\) in L/min, the white-box branch \cite{zhang2026pmbnn} used

\[S_{t} = \lambda_{1}\log q_{t} + \lambda_{2},\quad\quad T_{t} = \lambda_{3}\log q_{t} + \lambda_{4},\tag{S4}\]

\[M_{t} = {\widehat{H}}_{t}S_{t}T_{t},\quad\quad\Delta{\widehat{H}}_{t} \approx \lambda_{5}\Delta M_{t} + \lambda_{6}.\tag{S5}\]

Here \(S\), \(T\), and \(M\) are model stroke-volume, peripheral-resistance, and pressure proxies; \(\widehat{H}\) is neural HR. The physics loss averaged squared finite-difference residuals within personalized training activity groups, with no derivative across concatenation joins. Its numerical weight was \(10^{4}\). This weight scales a loss term; it does not establish physiological validity independently of the observations.

The six lower bounds were \((0.01,0.06, - 6,7,0.1, - 0.5)\), upper bounds \((0.03,0.15, - 2,20,0.6,0.5)\), and initial values \((0.02,0.10, - 5.3,10.5,0.44,0.3)\). A sigmoid transformation enforced the bounds. RMSprop used neural/parameter learning rates 0.005/0.025, decay 0.99, and gradient-norm clipping at 10. All primary and controlled fits used the final parameters after 2500 epochs. Within each person, controlled variants shared initialization and the frozen activity-wise 80:20 split. A deterministic seed derived from the dataset/recording identifier was reused across variants. The neural network and physiological branches used the same underlying \(\dot{V}O_{2}\) signal: the neural network branch received its standardized features and the constraint used its L/min conversion.

\subsection*{S4. Metrics, Benchmarks, and Statistical Detail}

For reference \(y_{i}\), estimate \({\widehat{y}}_{i}\), and their means \(\bar{y}\), \(\bar{\widehat{y}}\),

\[\mathrm{MAE} = n^{- 1}\sum_{i}^{}|{\widehat{y}}_{i} - y_{i}|,\tag{S6}\]

\[\mathrm{RMSE} = \sqrt{n^{- 1}\sum_{i}^{}({\widehat{y}}_{i} - y_{i})^{2}},\tag{S7}\]

\[R^{2} = 1 - \frac{\sum_{i}^{}({\widehat{y}}_{i} - y_{i})^{2}}{\sum_{i}^{}(y_{i} - \bar{y})^{2}},\tag{S8}\]

\[r = \frac{\sum_{i}^{}(y_{i} - \bar{y})({\widehat{y}}_{i} - \bar{\widehat{y}})}{\sqrt{\sum_{i}^{}(y_{i} - \bar{y})^{2}\sum_{i}^{}({\widehat{y}}_{i} - \bar{\widehat{y}})^{2}}}.\tag{S9}\]

MAE and RMSE are in bpm for HR and mL/s for \(\dot{V}O_{2}\). Correlation measures temporal association, not agreement. Module 1 intensity-classification accuracy was the correctly classified fraction; class recall was \(\mathrm{TP}_{k}/(\mathrm{TP}_{k} + \mathrm{FN}_{k})\) and balanced accuracy its mean over the three classes. True positives (TP) and false negatives (FN) refer to samples of the marker-defined reference class \(k\). HR-range compliance was \(n^{- 1}\sum_{i}^{}\mathbb{I}(40 \leq {\widehat{H}}_{i} \leq 220)\).

The direct-IMU ridge model used 12 penalty values logarithmically spaced from \(10^{- 3}\) to \(10^{4}\). Extra Trees used 360 trees, minimum leaf size 2, and square-root subsampling. HGB used 420 iterations, learning rate 0.035, and \(L_{2} = 0.03\). The multilayer perceptron used hidden widths 160 and 96, ReLU, dropout 0.10/0.08, and 2500 epochs of AdamW (learning rate 0.002). The sequence models used 90-s recent-sample windows. ResNet-34 used basic-block counts \((3,4,6,3)\) and initial width 24; ResNet-50 and ResNet-101 used bottleneck counts \((3,4,6,3)\) and \((3,4,23,3)\), with initial widths 16 and 12. CNN--LSTM used convolutional widths 48/64, kernels 5, and a 64-unit LSTM. Sequence models used 2500 epochs of AdamW (learning rate 0.001). Both neural benchmark types used SmoothL1 loss, AdamW weight decay \(10^{- 4}\), and gradient-norm clipping at 5. Minibatch sizes were \(\min(1024,\max(128,n_{\mathrm{train}}))\) for MLP and \(\min(512,\max(64,n_{\mathrm{train}}))\) for sequence models. Sequence windows were extracted across each participant's concatenated recording, with initial 90-s histories padded using the first feature frame. Wrist-sequence scaling used the complete unlabelled recording; wrist MLP scaling used personalized training rows. Target fitting used personalized training HR only. There was no early stopping or selection by test performance. These were offline implementations. Architecture references appear in the main article.

The eight direct MET controls used the same architectures and optimizer settings as their wrist counterparts, with \({\dot{V}O_{2}}_{\mathrm{MET}}\), its first difference, and its 20-s exponentially weighted mean replacing wrist features. Deep learning controls used 2500 epochs; sequence models formed 90-s histories. MET feature scaling used personalized training set for deep learning models and ridge regression, while trees required no scaling. The diagnostic pipeline instead converted MET to intensity and observation, applied Module 2, and supplied its output to Module 3. E1 was exactly the Table~S5 pipeline fit.

For each internal participant, Spearman \(\rho_{\mathrm{s}}\) was the correlation of average ranks of estimated HR and measured \(\dot{V}O_{2}\) on identical original test indices. Coefficients were summarized across eight participants, without pooling time samples. External \(\rho_{\mathrm{s}}\) was N/A since activity-MET values were not substituted for measured \(\dot{V}O_{2}\).

All tests paired people by their unique selected recording. Exact two-sided Wilcoxon probabilities enumerated the sign distribution of average absolute-difference ranks, excluding zero differences; all-zero differences yielded \(p_{\mathrm{H}} = 1\). Only Holm-adjusted \(p_{\mathrm{H}}\) values are reported. Each metric and validation setting formed a separate family: eight wrist benchmarks, eight MET benchmarks, four internal substitutions, or two external substitutions. Range compliance and \(\rho_{\mathrm{s}}\) had separate eight-comparison families.

\clearpage\onecolumn\raggedbottom

\noindent\begin{minipage}{\textwidth}

{\fontsize{7.5}{8.3}\selectfont\noindent Table S1. Participant-level internal validation (N=8). Panel A: Module 1 intensity-classification accuracy and class recall. Panel B: Module 2 oxygen uptake and Module 3 HR accuracy. Panel C: fitted Module 3 parameters. Neural fits use 2500 epochs. HR: heart rate; BA: balanced accuracy; Mod/Modhigh: moderate/moderate-high intensity; MAE: mean absolute error; RMSE: root mean squared error; R\textsuperscript{2}: coefficient of determination; r: Pearson correlation.\par}\vspace{3pt}

\vspace{3pt}\noindent \emph{Panel A}\par\vspace{2pt}

{\fontsize{8.0}{9.0}\selectfont
\setlength{\tabcolsep}{3pt}\renewcommand{\arraystretch}{1.0}
\begin{tabular}{>{\raggedright\arraybackslash}p{\dimexpr 0.070000\linewidth-6pt\relax}>{\centering\arraybackslash}p{\dimexpr 0.120000\linewidth-6pt\relax}>{\centering\arraybackslash}p{\dimexpr 0.130000\linewidth-6pt\relax}>{\centering\arraybackslash}p{\dimexpr 0.110000\linewidth-6pt\relax}>{\centering\arraybackslash}p{\dimexpr 0.180000\linewidth-6pt\relax}>{\centering\arraybackslash}p{\dimexpr 0.180000\linewidth-6pt\relax}>{\centering\arraybackslash}p{\dimexpr 0.210000\linewidth-6pt\relax}}
\toprule
\textbf{\textbf{ID}} & \textbf{\textbf{Raw}} & \textbf{\textbf{Smoothed}} & \textbf{\textbf{BA}} & \textbf{\textbf{Low recall}} & \textbf{\textbf{Mod recall}} & \textbf{\textbf{Modhigh recall}} \\
\midrule
1 & 0.89 & 0.89 & 0.85 & 0.96 & 0.98 & 0.61 \\
3 & 0.85 & 0.85 & 0.80 & 0.96 & 0.73 & 0.72 \\
5 & 0.68 & 0.68 & 0.62 & 0.73 & 0.78 & 0.36 \\
6 & 0.86 & 0.88 & 0.84 & 0.90 & 0.89 & 0.74 \\
7 & 0.88 & 0.88 & 0.85 & 0.91 & 0.91 & 0.73 \\
8 & 0.82 & 0.81 & 0.63 & 0.97 & 0.93 & 0.00 \\
9 & 0.84 & 0.84 & 0.76 & 0.88 & 0.95 & 0.45 \\
10 & 0.83 & 0.85 & 0.81 & 0.95 & 0.74 & 0.73 \\
\bottomrule
\end{tabular}
}

\vspace{3pt}\noindent \emph{Panel B}\par\vspace{2pt}

{\fontsize{8.0}{9.0}\selectfont
\setlength{\tabcolsep}{3pt}\renewcommand{\arraystretch}{1.0}
\begin{tabular}{>{\raggedright\arraybackslash}p{\dimexpr 0.060000\linewidth-6pt\relax}>{\centering\arraybackslash}p{\dimexpr 0.117500\linewidth-6pt\relax}>{\centering\arraybackslash}p{\dimexpr 0.117500\linewidth-6pt\relax}>{\centering\arraybackslash}p{\dimexpr 0.117500\linewidth-6pt\relax}>{\centering\arraybackslash}p{\dimexpr 0.117500\linewidth-6pt\relax}>{\centering\arraybackslash}p{\dimexpr 0.117500\linewidth-6pt\relax}>{\centering\arraybackslash}p{\dimexpr 0.117500\linewidth-6pt\relax}>{\centering\arraybackslash}p{\dimexpr 0.117500\linewidth-6pt\relax}>{\centering\arraybackslash}p{\dimexpr 0.117500\linewidth-6pt\relax}}
\toprule
 & \multicolumn{4}{>{\raggedright\arraybackslash}p{\dimexpr 0.470000\linewidth-6pt\relax}}{\textbf{\textbf{\textbf{Module 2:} \(\dot{V}O_{2}\) \textbf{(errors in mL/s)}}}} & \multicolumn{4}{>{\raggedright\arraybackslash}p{\dimexpr 0.470000\linewidth-6pt\relax}}{\textbf{\textbf{\textbf{Module 3: HR (errors in bpm)}}}} \\
\midrule
ID & MAE & RMSE & R\textsuperscript{2} & \(r\) & MAE & RMSE & R\textsuperscript{2} & \(r\) \\
1 & 2.72 & 4.02 & 0.76 & 0.91 & 7.8 & 12.9 & 0.73 & 0.86 \\
3 & 2.56 & 3.74 & 0.73 & 0.87 & 9.3 & 15.0 & 0.69 & 0.86 \\
5 & 4.68 & 7.70 & 0.19 & 0.56 & 7.5 & 9.6 & 0.65 & 0.81 \\
6 & 4.17 & 6.17 & 0.44 & 0.86 & 2.6 & 3.4 & 0.92 & 0.96 \\
7 & 1.58 & 2.28 & 0.90 & 0.95 & 4.7 & 6.3 & 0.92 & 0.97 \\
8 & 6.55 & 11.20 & \(-0.18\) & 0.46 & 15.4 & 22.3 & 0.08 & 0.52 \\
9 & 4.10 & 6.20 & 0.40 & 0.65 & 6.5 & 10.9 & 0.62 & 0.83 \\
10 & 1.95 & 2.85 & 0.82 & 0.92 & 5.3 & 9.1 & 0.89 & 0.95 \\
\bottomrule
\end{tabular}
}

\vspace{3pt}\noindent \emph{Panel C}\par\vspace{2pt}

{\fontsize{8.0}{9.0}\selectfont
\setlength{\tabcolsep}{3pt}\renewcommand{\arraystretch}{1.0}
\begin{tabular}{>{\raggedright\arraybackslash}p{\dimexpr 0.070000\linewidth-6pt\relax}>{\centering\arraybackslash}p{\dimexpr 0.155000\linewidth-6pt\relax}>{\centering\arraybackslash}p{\dimexpr 0.155000\linewidth-6pt\relax}>{\centering\arraybackslash}p{\dimexpr 0.155000\linewidth-6pt\relax}>{\centering\arraybackslash}p{\dimexpr 0.155000\linewidth-6pt\relax}>{\centering\arraybackslash}p{\dimexpr 0.155000\linewidth-6pt\relax}>{\centering\arraybackslash}p{\dimexpr 0.155000\linewidth-6pt\relax}}
\toprule
\textbf{\textbf{ID}} & \textbf{\(\lambda_{1}\)} & \textbf{\(\lambda_{2}\)} & \textbf{\(\lambda_{3}\)} & \textbf{\(\lambda_{4}\)} & \textbf{\(\lambda_{5}\)} & \textbf{\(\lambda_{6}\)} \\
\midrule
1 & 0.0122 & 0.1271 & \(-2.0000\) & 19.9669 & 0.3883 & 0.0037 \\
3 & 0.0123 & 0.1228 & \(-2.0006\) & 19.4461 & 0.4179 & 0.0012 \\
5 & 0.0111 & 0.1142 & \(-2.0000\) & 19.8066 & 0.4457 & \(-0.0023\) \\
6 & 0.0129 & 0.1338 & \(-2.0000\) & 19.9864 & 0.3725 & \(-0.0018\) \\
7 & 0.0128 & 0.1390 & \(-2.0005\) & 19.8880 & 0.3604 & 0.0072 \\
8 & 0.0123 & 0.1061 & \(-2.2405\) & 18.1567 & 0.5112 & \(-0.0058\) \\
9 & 0.0121 & 0.1188 & \(-2.0002\) & 19.7624 & 0.4232 & 0.0045 \\
10 & 0.0130 & 0.1437 & \(-2.0001\) & 19.9941 & 0.3438 & 0.0042 \\
\bottomrule
\end{tabular}
}

\end{minipage}\par\vspace{4pt}

\noindent\begin{minipage}{\textwidth}

{\fontsize{7.5}{8.3}\selectfont\noindent \textbf{Table S2.} Direct wrist-IMU-to-HR benchmark accuracy, median (minimum, maximum). HR: heart rate; IMU: inertial measurement unit; MAE/RMSE: mean absolute/root mean squared error (bpm); HGB: histogram gradient boosting; MLP: multilayer perceptron; ResNet: residual network; CNN--LSTM: convolutional neural network with long short-term memory; R\textsuperscript{2}: coefficient of determination; \(r\): Pearson correlation. \(p_{\mathrm{H}}\) is Holm-adjusted for paired MAE comparisons within each validation setting.\par}\vspace{3pt}

{\fontsize{7.2}{8.0}\selectfont
\setlength{\tabcolsep}{3pt}\renewcommand{\arraystretch}{1.0}
\begin{tabular}{>{\raggedright\arraybackslash}p{\dimexpr 0.170000\linewidth-6pt\relax}>{\centering\arraybackslash}p{\dimexpr 0.045000\linewidth-6pt\relax}>{\centering\arraybackslash}p{\dimexpr 0.180000\linewidth-6pt\relax}>{\centering\arraybackslash}p{\dimexpr 0.180000\linewidth-6pt\relax}>{\centering\arraybackslash}p{\dimexpr 0.160000\linewidth-6pt\relax}>{\centering\arraybackslash}p{\dimexpr 0.160000\linewidth-6pt\relax}>{\centering\arraybackslash}p{\dimexpr 0.105000\linewidth-6pt\relax}}
\toprule
\textbf{\textbf{Model}} & \textbf{\(N\)} & \textbf{\textbf{MAE}} & \textbf{\textbf{RMSE}} & \textbf{R\textsuperscript{2}} & \textbf{\(r\)} & \textbf{\(p_{\mathrm{H}}\) \textbf{(MAE)}} \\
\midrule
\multicolumn{7}{>{\raggedright\arraybackslash}p{\dimexpr 1.000000\linewidth-6pt\relax}}{\textbf{\emph{Internal validation:} \(N = 8\)}} \\
\midrule
\textbf{Wrist2HR-Twin} & \textbf{8} & \textbf{7.0 (2.6, 15.4)} & \textbf{10.3 (3.4, 22.3)} & \textbf{0.71 (0.08, 0.92)} & \textbf{0.86 (0.52, 0.97)} & \textbf{---} \\
MLP & 8 & 7.0 (4.5, 12.6) & 9.5 (6.0, 16.3) & 0.77 (0.51, 0.92) & 0.88 (0.84, 0.97) & 0.7422 \\
Ridge & 8 & 5.3 (2.5, 11.5) & 7.3 (4.0, 19.5) & 0.90 (\(-0.48\), 0.97) & 0.95 (0.50, 0.98) & 0.5 \\
Extra Trees & 8 & 4.8 (2.3, 6.2) & 7.3 (4.1, 11.3) & 0.84 (0.79, 0.97) & 0.94 (0.92, 0.99) & 0.0625 \\
HGB & 8 & 3.9 (1.6, 5.8) & 6.5 (2.2, 9.0) & 0.93 (0.83, 0.97) & 0.97 (0.91, 0.99) & 0.0625 \\
ResNet-34 & 8 & 2.5 (1.4, 3.7) & 3.8 (2.0, 6.7) & 0.97 (0.86, 0.98) & 0.99 (0.93, 0.99) & 0.0625 \\
ResNet-50 & 8 & 2.2 (1.1, 5.0) & 3.2 (1.5, 8.8) & 0.98 (0.70, 0.99) & 0.99 (0.86, 1.00) & 0.0625 \\
ResNet-101 & 8 & 2.5 (1.2, 3.5) & 3.5 (1.7, 6.3) & 0.98 (0.85, 0.99) & 0.99 (0.93, 1.00) & 0.0625 \\
CNN-LSTM & 8 & 2.4 (1.2, 3.7) & 3.4 (1.6, 6.3) & 0.97 (0.91, 0.98) & 0.99 (0.96, 0.99) & 0.0625 \\
\multicolumn{7}{>{\raggedright\arraybackslash}p{\dimexpr 1.000000\linewidth-6pt\relax}}{\textbf{\emph{External validation:} \(N = 33\)}} \\
\midrule
\textbf{Wrist2HR-Twin} & \textbf{33} & \textbf{13.8 (5.7, 22.8)} & \textbf{18.3 (7.5, 34.4)} & \textbf{0.10 (\(-1.27\), 0.52)} & \textbf{0.52 (\(-0.15\), 0.76)} & \textbf{--} \\
MLP & 33 & 8.4 (4.9, 18.6) & 11.9 (6.5, 24.6) & 0.55 (\(-1.17\), 0.94) & 0.80 (\(-0.24\), 0.99) & \(< 0.001\) \\
Ridge & 33 & 7.9 (3.1, 18.3) & 11.3 (4.9, 38.3) & 0.51 (\(-1.67\), 0.96) & 0.78 (0.15, 0.98) & \(< 0.001\) \\
Extra Trees & 33 & 6.5 (2.7, 11.9) & 9.2 (4.5, 16.9) & 0.70 (\(-0.02\), 0.98) & 0.86 (0.46, 0.99) & \(< 0.001\) \\
HGB & 33 & 6.8 (3.5, 13.2) & 10.4 (5.6, 23.2) & 0.62 (\(-0.46\), 0.97) & 0.83 (0.34, 0.99) & \(< 0.001\) \\
ResNet-34 & 33 & 8.0 (3.2, 14.9) & 11.8 (4.7, 22.5) & 0.53 (\(-2.05\), 0.99) & 0.76 (0.26, 0.99) & \(< 0.001\) \\
ResNet-50 & 33 & 7.3 (3.6, 12.6) & 10.5 (5.6, 21.8) & 0.54 (\(-1.20\), 0.98) & 0.79 (0.27, 0.99) & \(< 0.001\) \\
ResNet-101 & 33 & 8.0 (2.5, 13.0) & 12.8 (3.9, 20.9) & 0.45 (\(-1.72\), 0.99) & 0.71 (0.32, 1.00) & \(< 0.001\) \\
CNN-LSTM & 33 & 6.0 (3.3, 9.8) & 9.5 (5.3, 15.8) & 0.68 (\(-0.27\), 0.98) & 0.83 (0.31, 0.99) & \(< 0.001\) \\
\bottomrule
\end{tabular}
}

\end{minipage}\par\vspace{4pt}

\noindent\begin{minipage}{\textwidth}

{\fontsize{7.5}{8.3}\selectfont\noindent \textbf{Table S3.} HR plausibility relative to direct wrist-IMU benchmarks. Values are median (minimum, maximum). Range compliance is the percentage of held-out HR estimates within 40--220 bpm. Spearman \(\rho_{\mathrm{s}}\) compares estimated HR with measured oxygen uptake on identical internal test samples; this analysis is not applicable (N/A) externally because oxygen uptake was not measured. HR: heart rate; IMU: inertial measurement unit; HGB: histogram gradient boosting; MLP: multilayer perceptron; ResNet: residual network; CNN--LSTM: convolutional neural network with long short-term memory.\par}\vspace{3pt}

{\fontsize{7.2}{8.0}\selectfont
\setlength{\tabcolsep}{3pt}\renewcommand{\arraystretch}{1.0}
\begin{tabular}{>{\raggedright\arraybackslash}p{\dimexpr 0.200000\linewidth-6pt\relax}>{\centering\arraybackslash}p{\dimexpr 0.045000\linewidth-6pt\relax}>{\centering\arraybackslash}p{\dimexpr 0.270000\linewidth-6pt\relax}>{\centering\arraybackslash}p{\dimexpr 0.110000\linewidth-6pt\relax}>{\centering\arraybackslash}p{\dimexpr 0.265000\linewidth-6pt\relax}>{\centering\arraybackslash}p{\dimexpr 0.110000\linewidth-6pt\relax}}
\toprule
\textbf{\textbf{Model}} & \textbf{\(N\)} & \textbf{\textbf{HR in 40--220 bpm (\%)}} & \textbf{\(p_{\mathrm{H},\mathrm{range}}\)} & \textbf{\textbf{Spearman} \(\rho_{\mathrm{s}}\)} & \textbf{\(p_{\mathrm{H},\rho}\)} \\
\midrule
\multicolumn{6}{>{\raggedright\arraybackslash}p{\dimexpr 1.000000\linewidth-6pt\relax}}{\textbf{\emph{Internal validation:} \(N = 8\)}} \\
\midrule
\textbf{Wrist2HR-Twin} & \textbf{8} & \textbf{100.00 (100.00, 100.00)} & \textbf{---} & \textbf{0.806 (0.629, 0.923)} & \textbf{---} \\
MLP & 8 & 100.00 (100.00, 100.00) & 1.000 & 0.717 (0.420, 0.870) & 1.000 \\
Ridge & 8 & 100.00 (92.25, 100.00) & 1.000 & 0.705 (0.431, 0.921) & 1.000 \\
Extra Trees & 8 & 100.00 (100.00, 100.00) & 1.000 & 0.847 (0.553, 0.916) & 1.000 \\
HGB & 8 & 100.00 (100.00, 100.00) & 1.000 & 0.850 (0.682, 0.966) & 1.000 \\
ResNet-34 & 8 & 100.00 (100.00, 100.00) & 1.000 & 0.854 (0.652, 0.949) & 1.000 \\
ResNet-50 & 8 & 100.00 (100.00, 100.00) & 1.000 & 0.823 (0.578, 0.935) & 1.000 \\
ResNet-101 & 8 & 100.00 (100.00, 100.00) & 1.000 & 0.849 (0.595, 0.935) & 1.000 \\
CNN-LSTM & 8 & 100.00 (100.00, 100.00) & 1.000 & 0.857 (0.552, 0.917) & 1.000 \\
\multicolumn{6}{>{\raggedright\arraybackslash}p{\dimexpr 1.000000\linewidth-6pt\relax}}{\textbf{\emph{External validation:} \(N = 33\)}} \\
\midrule
\textbf{Wrist2HR-Twin} & \textbf{33} & \textbf{100.00 (100.00, 100.00)} & \textbf{--} & \textbf{N/A} & \textbf{N/A} \\
MLP & 33 & 100.00 (100.00, 100.00) & 1.000 & N/A & N/A \\
Ridge & 33 & 100.00 (98.72, 100.00) & 1.000 & N/A & N/A \\
Extra Trees & 33 & 100.00 (100.00, 100.00) & 1.000 & N/A & N/A \\
HGB & 33 & 100.00 (100.00, 100.00) & 1.000 & N/A & N/A \\
ResNet-34 & 33 & 100.00 (100.00, 100.00) & 1.000 & N/A & N/A \\
ResNet-50 & 33 & 100.00 (100.00, 100.00) & 1.000 & N/A & N/A \\
ResNet-101 & 33 & 100.00 (100.00, 100.00) & 1.000 & N/A & N/A \\
CNN-LSTM & 33 & 100.00 (100.00, 100.00) & 1.000 & N/A & N/A \\
\bottomrule
\end{tabular}
}

\end{minipage}\par\vspace{4pt}

\noindent\begin{minipage}{\textwidth}

{\fontsize{7.5}{8.3}\selectfont\noindent Table S4. Controlled substitutions and baseline for internal and external validation. HR MAE is median (minimum, maximum), in bpm. \(p_{\mathrm{H}}\) compares each substitution with the current pipeline (I0/E0), adjusted across four internal variants and two external variants. HR: heart rate; MAE: mean absolute error; MET: activity-derived metabolic equivalent of task; VO\textsubscript{2}: oxygen uptake.\par}\vspace{3pt}

{\fontsize{7.2}{8.0}\selectfont
\setlength{\tabcolsep}{3pt}\renewcommand{\arraystretch}{1.0}
\begin{tabular}{>{\raggedright\arraybackslash}p{\dimexpr 0.045000\linewidth-6pt\relax}>{\raggedright\arraybackslash}p{\dimexpr 0.425000\linewidth-6pt\relax}>{\raggedright\arraybackslash}p{\dimexpr 0.240000\linewidth-6pt\relax}>{\centering\arraybackslash}p{\dimexpr 0.180000\linewidth-6pt\relax}>{\centering\arraybackslash}p{\dimexpr 0.110000\linewidth-6pt\relax}}
\toprule
\textbf{\textbf{ID}} & \textbf{\textbf{Module 2 input}} & \textbf{\textbf{Module 3 input}} & \textbf{\textbf{HR MAE}} & \textbf{\(p_{\mathrm{H}}\)} \\
\midrule
\multicolumn{5}{>{\raggedright\arraybackslash}p{\dimexpr 1.000000\linewidth-6pt\relax}}{\textbf{\emph{Internal validation:} \(N = 8\)}} \\
\midrule
\textbf{I0} & \textbf{LOSO wrist-estimated intensity + LOSO wrist-estimated metabolic proxy} & \textbf{Module 2 output} & \textbf{7.0 (2.6, 15.4)} & \textbf{--} \\
I1 & Protocol intensity + the same wrist-estimated proxy as I0 & Module 2 output & 7.0 (3.0, 17.6) & 0.3906 \\
I2 & Protocol intensity + metabolic proxy from pelvis and bilateral-thigh IMUs & Module 2 output & 7.6 (2.8, 12.9) & 0.6406 \\
I3 & Protocol intensity + MET-derived metabolic proxy & Module 2 output & 4.9 (2.6, 7.2) & 0.1641 \\
I4 & Bypassed & Measured \(\dot{V}O_{2}\) & 5.0 (2.6, 7.4) & 0.1562 \\
\multicolumn{5}{>{\raggedright\arraybackslash}p{\dimexpr 1.000000\linewidth-6pt\relax}}{\textbf{\emph{External validation:} \(N = 33\)}} \\
\midrule
\textbf{E0} & \textbf{Estimated intensity + estimated metabolic proxy} & \textbf{Module 2 output} & \textbf{13.8 (5.7, 22.8)} & \textbf{--} \\
E1 & MET intensity + MET-derived metabolic proxy & Module 2 output & 5.1 (2.5, 12.4) & \(< 0.001\) \\
E2 & Bypassed & MET-derived \(\dot{V}O_{2}\) & 6.4 (2.7, 13.8) & \(< 0.001\) \\
\bottomrule
\end{tabular}
}

\end{minipage}\par\vspace{4pt}

\noindent\begin{minipage}{\textwidth}

{\fontsize{7.5}{8.3}\selectfont\noindent \textbf{Table S5.} MET-to-HR diagnostic comparison with all eight benchmark architectures (\(N = 33\) people). The pipeline result is the same MET substitution as E1 in Table S4. Values are median (minimum, maximum); MAE/RMSE are in bpm. \(p_{\mathrm{H}}\) is Holm-adjusted across eight paired MAE comparisons. MET: metabolic equivalent of task; HR: heart rate; MAE/RMSE: mean absolute/root mean squared error; HGB: histogram gradient boosting; MLP: multilayer perceptron; ResNet: residual network; CNN--LSTM: convolutional neural network with long short-term memory; R\textsuperscript{2}: coefficient of determination; \(r\): Pearson correlation.\par}\vspace{3pt}

{\fontsize{7.2}{8.0}\selectfont
\setlength{\tabcolsep}{3pt}\renewcommand{\arraystretch}{1.0}
\begin{tabular}{>{\raggedright\arraybackslash}p{\dimexpr 0.170000\linewidth-6pt\relax}>{\centering\arraybackslash}p{\dimexpr 0.045000\linewidth-6pt\relax}>{\centering\arraybackslash}p{\dimexpr 0.180000\linewidth-6pt\relax}>{\centering\arraybackslash}p{\dimexpr 0.180000\linewidth-6pt\relax}>{\centering\arraybackslash}p{\dimexpr 0.160000\linewidth-6pt\relax}>{\centering\arraybackslash}p{\dimexpr 0.160000\linewidth-6pt\relax}>{\centering\arraybackslash}p{\dimexpr 0.105000\linewidth-6pt\relax}}
\toprule
\textbf{\textbf{Model}} & \textbf{\(N\)} & \textbf{\textbf{MAE}} & \textbf{\textbf{RMSE}} & \textbf{R\textsuperscript{2}} & \textbf{\(r\)} & \textbf{\(p_{\mathrm{H}}\) \textbf{(MAE)}} \\
\midrule
\textbf{Wrist2HR-Twin} & \textbf{33} & \textbf{5.1 (2.5, 12.4)} & \textbf{7.9 (3.2, 23.3)} & \textbf{0.83 (\(-0.74\), 0.99)} & \textbf{0.91 (0.24, 1.00)} & \textbf{--} \\
MLP & 33 & 7.1 (2.5, 14.2) & 10.0 (3.1, 22.7) & 0.69 (\(-0.65\), 0.99) & 0.89 (\(-0.05\), 1.00) & \(< 0.001\) \\
Ridge regression & 33 & 9.9 (3.4, 15.2) & 13.8 (5.8, 21.0) & 0.40 (\(-0.33\), 0.94) & 0.74 (\(-0.10\), 0.98) & \(< 0.001\) \\
Extra Trees & 33 & 8.5 (4.1, 12.2) & 11.6 (5.8, 18.5) & 0.59 (\(-0.14\), 0.93) & 0.92 (0.23, 1.00) & \(< 0.001\) \\
HGB & 33 & 4.8 (2.1, 10.9) & 7.1 (3.0, 23.0) & 0.85 (\(-0.49\), 1.00) & 0.95 (0.26, 1.00) & 0.662 \\
ResNet-34 & 33 & 5.0 (2.0, 8.4) & 8.0 (3.6, 12.4) & 0.81 (\(-0.02\), 0.99) & 0.91 (0.38, 1.00) & 0.558 \\
ResNet-50 & 33 & 6.1 (1.7, 19.4) & 8.5 (3.0, 26.6) & 0.81 (\(-0.93\), 1.00) & 0.91 (0.28, 1.00) & 0.662 \\
ResNet-101 & 33 & 5.7 (2.2, 10.7) & 8.9 (3.1, 26.3) & 0.78 (\(-0.89\), 0.98) & 0.91 (0.29, 1.00) & 0.662 \\
CNN-LSTM & 33 & 4.0 (1.6, 7.7) & 7.0 (2.3, 14.6) & 0.88 (0.18, 0.99) & 0.94 (0.57, 1.00) & \(< 0.001\) \\
\bottomrule
\end{tabular}
}

\end{minipage}\par\vspace{4pt}

\noindent\begin{minipage}{\textwidth}

{\fontsize{7.5}{8.3}\selectfont\noindent \textbf{Table S6.} Operational activity-MET dictionary used for external diagnostic substitutions. MET: metabolic equivalent of task.\par}\vspace{3pt}

\begin{minipage}[t]{.49\textwidth}\fontsize{7.2}{8}\selectfont

\setlength{\tabcolsep}{3pt}\renewcommand{\arraystretch}{1.0}

\begin{tabular}{>{\raggedright\arraybackslash}p{\dimexpr .80\linewidth-6pt\relax}>{\centering\arraybackslash}p{\dimexpr .20\linewidth-6pt\relax}}

\toprule

\textbf{\textbf{Activity label}} & \textbf{\textbf{Central MET}} \\\midrule

Lying & 1.0 \\

Lying on bed & 1.0 \\

Watching TV & 1.0 \\

Sitting & 1.3 \\

Standing & 1.5 \\

Car driving & 1.5 \\

Computer work & 1.5 \\

Transition from sideways to the back while lying & 1.8 \\

Slowly sitting on chair & 2.0 \\

Rapidly sitting on chair & 2.3 \\

Lying on back and getting up slowly & 2.3 \\

Lying on back and getting up normally & 2.8 \\

Nearly sitting on chair and getting up & 2.8 \\

Ironing & 2.3 \\

Folding laundry & 2.3 \\

Swinging hands & 2.5 \\

Walking slowly & 2.8 \\

\bottomrule\end{tabular}\end{minipage}\hfill%
\begin{minipage}[t]{.49\textwidth}\fontsize{7.2}{8}\selectfont

\setlength{\tabcolsep}{3pt}\renewcommand{\arraystretch}{1.0}

\begin{tabular}{>{\raggedright\arraybackslash}p{\dimexpr .80\linewidth-6pt\relax}>{\centering\arraybackslash}p{\dimexpr .20\linewidth-6pt\relax}}

\toprule

\textbf{\textbf{Activity label}} & \textbf{\textbf{Central MET}} \\\midrule

House cleaning & 3.0 \\

Walking & 3.3 \\

Climbing down slowly & 3.0 \\

Descending stairs & 3.5 \\

Climbing down normally & 3.5 \\

Vacuum cleaning & 3.5 \\

Walking quickly & 4.3 \\

Nordic walking & 5.5 \\

Climbing up slowly & 6.0 \\

Cycling & 6.8 \\

Jogging & 7.0 \\

Playing soccer & 7.0 \\

Jumping & 8.0 \\

Running & 8.0 \\

Ascending stairs & 8.8 \\

Climbing up normally & 8.8 \\

Rope jumping & 10.0 \\

\bottomrule\end{tabular}\end{minipage}

\end{minipage}

\end{document}